\documentclass[acmsmall,screen,nonacm]{acmart}

\AtBeginDocument{%
  }

\setcopyright{none}
\acmJournal{CSUR}

\usepackage{tabularx}

\begin{document}



\title{Towards Representative TinyML Benchmarks Through a Systematic Mapping of the Literature}

\author{Camily Alves Eschiabel}
\email{camily.eschiabel@inf.ufrgs.br}
\orcid{0009-0001-5102-8738}
\correspondingauthor
\affiliation{%
  \department{Instituto de Informática}
  \institution{Universidade Federal do Rio Grande do Sul}
  \city{Porto Alegre}
  \state{Rio Grande do Sul}
  \country{Brazil}}

\author{Gabriel Luca Nazar}
\email{glnazar@inf.ufrgs.br}
\orcid{0000-0001-7202-7139}
\affiliation{%
  \department{Instituto de Informática}
  \institution{Universidade Federal do Rio Grande do Sul}
  \city{Porto Alegre}
  \state{Rio Grande do Sul}
  \country{Brazil}}



\begin{abstract}
Tiny Machine Learning (TinyML) runs machine learning models on microcontrollers, and its benchmarks steer what hardware and software are optimized for. A systematic mapping of 266 highly cited studies from 2021 to 2026, 191 eligible, characterizes the applications and models the field studies. Image and audio classification remain central, but sensor time series are nearly as frequent, and models extend beyond convolutional networks. The established benchmarking suite for TinyML covers classical tasks and models, but not newer research directions, which appear in multiple studies. Candidate workloads for future benchmark revisions are derived, with data and scripts released.
\end{abstract}



\maketitle


\section{Introduction}
\label{sec:intro}

Although modern machine learning has achieved remarkable results by scaling architectures like Large Language Models (LLMs) to billions or trillions of parameters, relying on cloud data centers imposes high energy, latency, and communication overheads \cite{Luccioni2023}. Tiny Machine Learning (TinyML) takes the opposite approach. Instead of scaling models up, it designs models small enough to run on devices with hundreds of kilobytes of memory and milliwatt-level power budgets, such as microcontrollers (MCUs) \cite{Warden2019, Banbury2021benchmarking}. The field emerged from early research on small-footprint keyword spotting for always-on mobile devices, running on low-power digital signal processors \cite{Chen2014, Sainath2015, Warden2019}, which was adapted to microcontrollers \cite{Zhang2018}. \citet{Warden2019} later characterized TinyML as neural network inference below 1~mW, a power budget that allows battery-operated devices to run for months or years.

A natural question, then, is what such small models are good for. An MCU-scale model is far less capable than an LLM, but TinyML does not compete on capacity. It competes on deployment reach. Like other forms of edge AI, which run inference near the data source rather than in a data center, TinyML keeps data on the device to preserve privacy, eliminates network dependence to improve reliability and latency, and avoids wireless transmission costs that, at this scale, exceed the energy cost of computation \cite{Banbury2021benchmarking, Banbury2021mlperf, Millar2025}. What sets TinyML apart from conventional edge AI is its target hardware. MCUs cost a fraction of typical edge processors, are small enough to be embedded in wearables, appliances, and sensors, and draw so little power that always-on, battery-powered sensing becomes practical \cite{Warden2019, Banbury2021benchmarking, Banbury2021mlperf}. These traits allow intelligence to be placed in devices where a more powerful processor would be too expensive, too large, or too power-hungry. For many real-world applications, these properties are not a convenience but a requirement.

This requirement is evident across a wide range of domains. TinyML has enabled fall detection for older adults via wearable sensors \cite{Musci2021}, sign language classification in smart gloves \cite{DelPreto2022}, prosthetic hand control from muscle signals \cite{Kanipriya2024}, forest fire detection from acoustic and visual data \cite{Peruzzi2023}, among many others. In none of these scenarios would a large, remotely hosted model be a practical alternative. A prosthesis must respond within milliseconds, a glove must work wherever its user goes, and sensors deep in a forest cannot rely on continuous network coverage. Many of these works build on established machine learning techniques; their contribution lies in adapting them to run autonomously on resource-constrained devices, enabling applications that would otherwise be impractical.

\begin{figure}[ht]
  \centering
  \includegraphics[width=0.5\linewidth]{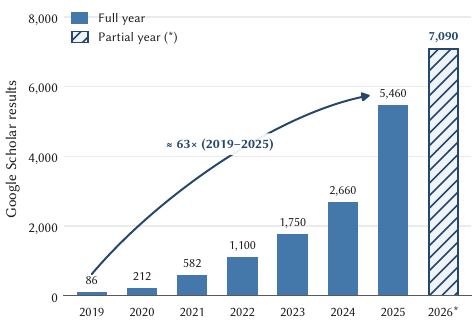}
  \caption{Google Scholar results per year for ``TinyML'' (consulted on 2026-11-19), with the number of results above each bar. The hatched 2026 bar covers only part of the year.}
  \Description{Bar chart of yearly Google Scholar results for the term TinyML, rising from 86 in 2019 to 5,460 in 2025, about 63 times more, and to 7,090 in the partial year 2026.}
  \label{fig:growth}
\end{figure}

Since 2019, the field has grown fast. From 2019 to 2025, the number of Google Scholar results for the term grew about 63 times, as \autoref{fig:growth} shows. MCUs have also become much more capable, and recent ones run at hundreds of MHz, have several MB of on-chip memory, and include vector instructions or dedicated neural processing units \cite{stm32n6, Millar2025, Fanariotis2025}. As a result, the original limits of TinyML no longer describe all the hardware the field uses, and the term is sometimes also applied to models deployed on much more powerful hardware (\autoref{sec:res-rq2}). The terminology itself is also evolving, and some authors use the term \textit{tiny deep learning} for the subset of TinyML that runs deep neural networks under the constraints of microcontrollers, which accounts for much of the field \cite{Somvanshi2025}. For these reasons, this study adopts an operational definition of TinyML, based on \citet{Warden2019} and \citet{Banbury2021mlperf}.

The diversity of hardware, software, and applications in TinyML makes results hard to compare across studies. Shared benchmarks address this by enabling systematic evaluation, and they also guide where the community directs its efforts \cite{Banbury2021benchmarking}. In TinyML, the main effort in this direction is MLPerf Tiny, the first industry-standard benchmark suite \cite{Banbury2021mlperf}. Defined in 2020 by an industry and academic working group, the suite was designed around diversity, feasibility, and industry relevance \cite{Banbury2021benchmarking}. Although the group mapped broad use cases, such as activity detection and predictive maintenance, the need for a practical and reproducible benchmark narrowed the final suite to a few representative audio and image workloads \cite{Banbury2021benchmarking, Banbury2021mlperf}. Since then, the TinyML literature has grown considerably, making it worth revisiting how well these workloads still reflect current research.

Existing surveys provide valuable overviews of TinyML, typically organizing applications by sector \cite{Abadade2023} or by machine learning technique \cite{Capogrosso2024}. While useful for mapping the field, these taxonomies do not examine the literature from a benchmark perspective, which requires characterizing workloads by their data type, task, model architecture, and learning paradigm, alongside their reported hardware resources. Even surveys that discuss MLPerf Tiny mainly describe its design and scope without comparing its workloads with those in published studies \cite{Ray2022, Somvanshi2025} (\autoref{sec:related}). To the best of our knowledge, no study has yet mapped the TinyML literature into benchmark workloads to assess MLPerf Tiny's coverage. This study takes a first step in this direction: it maps the recent TinyML literature into benchmark workloads and, from this map, derives candidate workloads for future benchmark revisions.

To this end, we conducted a systematic mapping study of the TinyML literature published between 2021 and 2026 across IEEE Xplore, Scopus, and Google Scholar (\autoref{sec:methodology}), aiming to identify the machine learning applications and architectures of greatest current interest and assess how well they are covered by the field's standard benchmark suite. The main contributions of this paper are:

\begin{itemize}
    \item A systematic map of the TinyML literature, assessing how many studies meet an operational definition of TinyML and characterizing their study types, workloads, models, learning paradigms, and reported hardware resources.
    \item A comparison of the literature with MLPerf Tiny along four dimensions (data type and task, dataset, architecture, and learning paradigm), examining where the benchmark aligns with or differs from current research, alongside the benchmark limitations reported by the studies themselves.
    \item A set of evidence-based candidate workloads and measurement recommendations for future benchmark revisions, derived from the mapping and grounded in tasks, data types, and model families that already appear together in studies deployed on microcontrollers.
    \item A public catalog of TinyML workloads, together with the mapping protocol, the extraction records, and the scripts that compute every number reported in the paper.
    \item An analysis of which applications highlighted by existing surveys have already been implemented and which remain open, providing a basis for future research directions.
\end{itemize}

The rest of this paper is organized as follows. \autoref{sec:background} introduces TinyML, its hardware constraints, and MLPerf Tiny, whose workloads serve as reference throughout the study. \autoref{sec:related} reviews existing TinyML surveys and clarifies how this study complements them. \autoref{sec:methodology} describes the mapping protocol, from search and sample selection to language-model-assisted data extraction and manual verification. \autoref{sec:results} presents the results for each research question. \autoref{sec:discussion} interprets these findings, discusses candidate workloads for future benchmark revisions, and examines implications for researchers, benchmark maintainers, and hardware developers, along with future directions and threats to validity. Finally, \autoref{sec:conclusion} concludes the paper.
\section{Background}
\label{sec:background}

This section introduces the concepts used throughout the paper. \autoref{sec:bg-tinyml} defines TinyML by its hardware limits and development workflow, and \autoref{sec:bg-terms} distinguishes it from related terms, such as edge AI. \autoref{sec:bg-benchmarking} discusses the obstacles to benchmarking TinyML systems, and \autoref{sec:bg-mlperf} describes MLPerf Tiny and why version~1.3 serves as our reference.

\subsection{Tiny Machine Learning}
\label{sec:bg-tinyml}

The term Tiny Machine Learning (TinyML) refers to running machine learning models on ultra-low-power, resource-constrained hardware such as microcontrollers (MCUs) and other embedded systems. \citet{Warden2019} define it by power, as a neural network model running at a power consumption below 1~mW, which allows a device powered by a coin battery to last about a year. This limit points to embedded devices as the hardware platform, which, at the time, typically had less than 1~MB of flash and seldom more than 512~KB of SRAM \cite{Warden2019}. Since then, MCUs have gained more memory and dedicated neural accelerators \cite{Millar2025}, so the operational definition adopted in this study (\autoref{sec:criteria}) allows up to about 1 to 2~MB of on-chip SRAM. The goal remains to enable local, low-latency, and private inference on the device that collects the data, without depending on cloud infrastructure \cite{Banbury2021mlperf}.

A typical TinyML development workflow consists of four steps: (i) training the model off-device, on servers or workstations; (ii) optimizing and compressing it through techniques such as quantization (e.g., from 32-bit floating point to 8-bit integers), pruning, and distillation; (iii) converting it into a form that runs on the microcontroller, either C/C++ code generated by a compiler or a model file executed by an inference runtime such as TensorFlow Lite Micro; and (iv) deploying it and running inference on the target device. Some studies depart from this workflow by training or adapting models on the device itself (\autoref{sec:res-rq4}).

\subsection{TinyML and Related Terms}
\label{sec:bg-terms}

\begin{figure}[ht]
  \centering
  \includegraphics[width=0.7\linewidth]{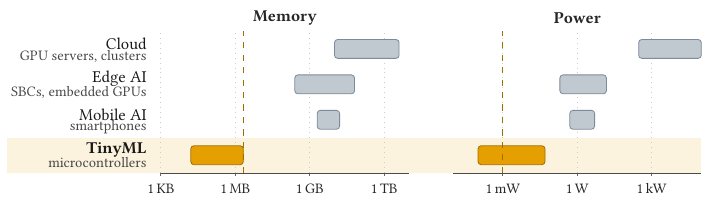}
  \caption{Approximate memory and power ranges of the hardware classes discussed in this section, on logarithmic scales, compiled from \cite{Warden2019, Prakash2023, Sipola2022, Cai2022} and vendor specifications \cite{NVIDIA_JetsonOrin, NVIDIA_DGXGB200}. TinyML lies at the lower end of both dimensions. Dashed lines mark the 1~mW limit of \citet{Warden2019} and the on-chip SRAM limit of about 2~MB in the operational definition adopted in this study (\autoref{sec:criteria}).}
  \Description{Two side-by-side range charts, memory on the left and power on the right, both on logarithmic scales, with one row per hardware class. TinyML on microcontrollers spans kilobytes to about 2 MB and about 0.1 to 50 mW. Mobile AI on smartphones spans about 2 to 16 GB and 0.5 to 5 W. Edge AI on single-board computers and embedded GPUs spans about 256 MB to 64 GB and 0.2 to 60 W. Cloud GPU servers and clusters span tens of gigabytes to terabytes and hundreds of watts to about 120 kW.}
  \label{fig:spectrum}
\end{figure}

TinyML is often used interchangeably with broader terms, such as edge AI, mobile AI, and on-device or embedded machine learning, but these terms describe different classes of hardware. Edge AI refers to running machine learning near the source of the data rather than in the cloud, on devices that range from desktop computers to single-board computers such as the Raspberry Pi and embedded GPU platforms such as NVIDIA Jetson \cite{Sipola2022}. Mobile AI refers to running models on smartphones and similar devices \cite{Cai2022}, which have gigabytes of memory \cite{Prakash2023} and a general-purpose operating system. TinyML is the most constrained end of this spectrum, as \autoref{fig:spectrum} shows. \citet{Warden2019} separate it from single-board computers and embedded GPUs, noting that even the smallest Raspberry Pi draws hundreds of milliwatts, similar to the main CPU of a phone, and that a Jetson board can use up to 12~W, while a microcontroller can run at less than 1~mW. Current Jetson modules reach 60~W \cite{NVIDIA_JetsonOrin}.
 
A model can therefore be designed for resource-constrained devices without being TinyML. Lightweight architectures, such as MobileNet, and compression techniques, such as quantization and pruning, are used across all of these classes of hardware, and a model that is small by the standards of a smartphone or a single-board computer may still be far too large for an MCU. What defines TinyML is not the effort to reduce a model, but the hardware on which it runs. This is a microcontroller-class device, without a general-purpose operating system, with memory measured in kilobytes or a few megabytes, and power consumption in the milliwatt range. This distinction matters in practice, because the term TinyML is also applied to models that run only on single-board computers or smartphones, or in which the microcontroller only collects data that are processed elsewhere (\autoref{sec:res-rq2}). For this reason, this study adopts an operational definition of TinyML based on the hardware on which inference runs (\autoref{sec:criteria}).

\subsection{Benchmarking in TinyML}
\label{sec:bg-benchmarking}

A benchmark is a tool, coupled with a methodology, for evaluating and comparing systems with respect to specific characteristics, such as performance. It is characterized by its metrics, its workloads, and its measurement methodology \cite[p.~4]{Kounev2020}. Standardized benchmarks have become widely accepted tools for comparing products and evaluating methodological approaches \cite{vonKistowski2015}. In machine learning benchmarks, each workload is typically defined by a task, a dataset, a reference model, and a quality target, and run rules define what submitters may change \cite{Banbury2021mlperf}. Existing machine learning benchmarks, however, use models with peak memory requirements in the order of gigabytes, far beyond what microcontrollers provide \cite{Banbury2021benchmarking}. The designers of MLPerf Tiny identify the following obstacles to building a benchmark for TinyML systems \cite{Banbury2021benchmarking, Banbury2021mlperf}.

\begin{enumerate}
    \item \textbf{Hardware and software heterogeneity.} Devices range from general-purpose microcontrollers to specialized architectures, and a device under test may lack features that benchmarks usually assume, such as a system clock or a debug interface. Models can be deployed through hand-written code, vendor-specific code generators, or interpreters such as TensorFlow Lite Micro, and each vendor tends to provide its own tools. A benchmark must therefore balance comparability with representativeness, since restricting the deployment stack penalizes systems that rely on their own tools, while leaving it open makes results harder to compare \cite{Banbury2021benchmarking}.
    \item \textbf{Energy measurement.} Power consumption is a defining feature of TinyML systems, but devices differ by orders of magnitude in power, which makes accurate measurement across this range difficult, and the scope of the measurement is hard to define when data paths, preprocessing steps, peripherals, and firmware vary between devices \cite{Banbury2021benchmarking}. MLPerf Tiny measures energy with an external energy monitor that supplies the device \cite{Banbury2021mlperf}. Outside such a controlled setup, energy values are only comparable when their scope and measurement method are known.
    \item \textbf{Limited memory.} Microcontrollers typically have a few hundred kilobytes of memory, so the reference models must be small, and any overhead of the benchmark itself can make it too large to fit \cite{Banbury2021benchmarking}. These devices also lack the resources to run a complete benchmark locally, such as file input and output, so MLPerf Tiny runs the benchmark through a host computer that sends inputs to the device and collects its results \cite{Banbury2021mlperf}.
    \item \textbf{Preprocessing and streaming.} In time-domain tasks, such as keyword spotting and anomaly detection, inputs arrive as continuous streams and are converted into features, such as spectrograms, before inference. The first version of MLPerf Tiny measures only model inference and leaves preprocessing out of the measurement window, and its authors note that both options have drawbacks \cite{Banbury2021mlperf}. If feature extraction is excluded and submitters may change it, a submitter could move most of the model into the feature extraction step, so that it runs outside the measurement window. If feature extraction is included, the benchmark overstates its cost, because each one-second audio clip is processed in isolation, which requires 40 feature extraction cycles for a single inference. In a deployed system that processes a continuous stream, consecutive inferences overlap in time, and information from previous time steps can be reused. The authors list preprocessing and streaming inputs among the limitations to address in future versions \cite{Banbury2021mlperf}, and the streaming wake word workload added in version~1.3 is a first step in this direction (\autoref{sec:bg-mlperf}).
\end{enumerate}

Because of these obstacles, a single number rarely describes a TinyML system. MLPerf Tiny reports accuracy, latency, and energy together to capture the trade-offs between them \cite{Banbury2021mlperf}, and memory footprint (RAM and flash) is an equally important constraint on microcontrollers. Each of these values is only meaningful when its scope and measurement method are known. 

\subsection{MLPerf Tiny}
\label{sec:bg-mlperf}

MLPerf Tiny is an open-source benchmark suite for TinyML systems, developed by a working group of organizations from industry and academia and maintained by MLCommons \cite{Banbury2021mlperf}. Each workload of the suite is defined by a task, a dataset, a reference model, and a quality target, and comes with a reference implementation that includes training scripts, a trained model, and code for the device \cite{Banbury2021mlperf}. For most workloads, the quality target is top-1 accuracy. For anomaly detection, where the model outputs an anomaly score that is compared with a threshold, the target is the area under the receiver operating characteristic curve (AUC), which measures how well the scores separate normal from anomalous samples across all possible thresholds, from 0.5 for random scores to 1 for perfect separation \cite{Banbury2021mlperf}. The streaming wake word workload instead limits the number of false positives and false negatives \cite{MLCommonsTinyRules}. The benchmark measures inference latency and model quality, and energy per inference can be measured as an optional metric \cite{Banbury2021benchmarking, Banbury2021mlperf}.

Submissions are made to one of two divisions. In the \textit{Closed Division}, submitters must use the same models, datasets, and quality targets as the reference implementation. Post-training quantization with the provided calibration data is allowed, but retraining or replacing the weights is not. In the \textit{Open Division}, submitters may change the model, the training scripts, and the training data, and the quality target does not apply, although the quality obtained must be reported. Submissions to this division are evaluated on the same test dataset as the Closed Division and must document how they deviate from the reference implementation \cite{Banbury2021mlperf, MLCommonsTinyRules}.

MLPerf Tiny does not prescribe the hardware. Its reference implementations run on a reference board, which provides a baseline result, but each submitter implements the benchmarks on its own hardware and software stack, and results are reported per system \cite{Banbury2021mlperf}. The first round of submissions already included microcontrollers, neural network accelerators, and FPGAs, with power consumption ranging from microwatts to watts \cite{Banbury2021mlperf}. The suite therefore represents hardware through the systems submitted to it rather than through its workloads. For this reason, this study compares the literature with the workloads of the suite, and reports the hardware used by the studies separately (\autoref{sec:res-rq5}).

The first version of the suite (v0.5), with its first round of results in 2021, had four workloads: keyword spotting, visual wake words, image classification, and anomaly detection \cite{Banbury2021mlperf}. Version~1.3, released in September 2025, added a streaming wake word workload, which detects a target word in a continuous audio stream and runs feature extraction on the device \cite{MLCommons2025, MLCommons2025tech}. Results are submitted by organizations, reviewed by the other submitters and a review committee, and published by MLCommons on its website \cite{Banbury2021mlperf}, so official submissions may not appear in scientific papers.

This paper adopts MLPerf Tiny v1.3 as its main reference, since it was the most recent version when the protocol was defined. In the v1.4 round, released in July 2026, the five benchmarks remained in their v1.3 versions \cite{MLCommonsTinyResults}. As \autoref{tab:mlperf} shows, the five workloads are based on audio or image data. All workloads are trained off the device and run inference on the device.

\begin{table}[htbp]
  \caption{Workloads of MLPerf Tiny v1.3 used as reference \cite{MLCommons2025tech}, with the data type and task used to compute coverage (\autoref{sec:analysis}).}
  \label{tab:mlperf}
  \footnotesize
  \begin{tabular}{lllll}
    \toprule
    Workload & Dataset & Reference model & Data type & Task\\
    \midrule
    Keyword spotting (KWS) & Google Speech Commands v2 & DS-CNN & Audio & Multiclass\\
    Visual wake words (VWW) & Visual Wake Words (COCO) & MobileNetV1 0.25x & Image & Binary\\
    Image classification (IC) & CIFAR-10 & ResNet-8 & Image & Multiclass\\
    Anomaly detection (AD) & ToyADMOS (toy car) & Dense autoencoder & Audio & Anomaly\\
    Streaming wake word (STRM) & Speech Commands + MUSAN & 1D DS-CNN & Audio & Binary\\
    \bottomrule
  \end{tabular}
\end{table}

According to MLCommons, the five tasks reflect patterns that recur in commercial TinyML products, and no benchmark can cover every embedded AI workload \cite{MLCommons2026}. The designers of the suite also planned for it to evolve, with new benchmarks for application domains such as wearables, medical devices, and environmental monitoring, and reference models with additional architectures, such as recurrent networks \cite{Banbury2021mlperf}. Some studies in our sample also point to limitations of the suite, such as the scope of its tasks and the treatment of on-device preprocessing. We collect these limitations in \autoref{sec:res-rq6} and relate them to the findings of the mapping in \autoref{sec:discussion}.
\section{Related Surveys}
\label{sec:related}

The surveys discussed in this section come from the sample of our mapping study (\autoref{sec:methodology}). Of its 56 surveys, we focus on nine that give a broad view of the TinyML literature, follow a systematic method, or discuss MLPerf Tiny.

One of the earliest efforts to systematize the field is that of \citet{HanSiebert2022}, who follow the Preferred Reporting Items for Systematic Reviews and Meta-Analyses (PRISMA) guidelines \cite{Page2021} and analyze 47 publications from 2019 to 2021 in terms of hardware, frameworks, datasets, use cases, and models. Most of these publications are academic studies, but the sample also includes grey literature, that is, sources not published through peer-reviewed venues, such as a technical report and a working paper. Theirs is also the only survey we found that counts the use cases of the literature as a whole. Among the 23 studies assigned to one, the most frequent were keyword spotting (26\%), image classification (17\%), and visual wake words (13\%), three tasks of MLPerf Tiny. This snapshot is consistent with the choices of the suite, but it predates much of the later growth of the field, and comparing the literature with the benchmark was not among the goals of the study.

Other surveys from the same period give more attention to benchmarking. \citet{Ray2022} reviews the tool sets, key enablers, and frameworks of TinyML and identifies the main challenges of the field, among them benchmarking. In this context, he describes version 0.5 of MLPerf Tiny and points out long-term stability issues, the need to add new workloads over time, and the lack of support for streaming inputs and preprocessing; the latter was partly addressed in version 1.3, which added a streaming wake word workload \cite{MLCommons2025tech}. \citet{Schizas2022} conduct a systematic review that compares boards, frameworks, and libraries, and discuss the challenges of benchmarking TinyML systems: measuring energy across devices whose consumption and data paths differ widely, fitting a benchmark into memories about two orders of magnitude smaller than those of conventional machine learning systems, accommodating heterogeneous hardware, and the lack of datasets suited to low-power sensors. Both works focus on what a benchmark must address, rather than on which applications the literature studies.

Applications become the organizing axis of \citet{Abadade2023}, who conduct a systematic literature review and propose a taxonomy of TinyML applications in four sectors, namely environment, smart farming, health, and anomaly detection, chosen based on the volume of existing publications. The work illustrates the potential of TinyML in each sector through representative studies and, for smart farming, also counts the studies by application. MLPerf Tiny appears as a source of reference values, in a version that the authors describe as still at an early stage.

\citet{Capogrosso2024} also follow PRISMA and reach 86 studies published from 2018 to 2024. Their focus is machine learning, with a taxonomy of techniques for model optimization, model design, and learning paradigms, and applications appear as the distribution of domains within each technique. From this distribution, the authors observe that most efforts in TinyML applications focus on anomaly detection. They also list benchmarking among the open challenges of the field, pointing to the obstacles discussed in \autoref{sec:bg-benchmarking}, namely low power, limited memory, and hardware and software heterogeneity.

\citet{Njor2024} review the TinyML stack for predictive maintenance and observe that most TinyML research focuses on image and audio classification, and that TinyML datasets have been dominated by Visual Wake Words and Google Speech Commands. They also note that the anomaly detection workload of MLPerf Tiny is, to their knowledge, the only predictive maintenance benchmark targeting TinyML, and that its dataset, ToyADMOS, is based on recordings of miniature machines, whose signals may differ from those of industrial equipment.

\citet{Han2026} take a different approach and present a bibliometric analysis of 392 publications from 2020 to 2024, retrieved with the terms ``tinyml'' and ``tiny machine learning''. They map the growth of publications, international collaboration, the main contributors, and the core research themes of the field, and propose future directions such as sustainable hardware, federated learning, and ethical frameworks. As a bibliometric study, it characterizes the literature through its publication metadata and keywords rather than through the workloads that the studies implement, and it does not address benchmarking.

More recent surveys also comment on the scope of the benchmark. \citet{Somvanshi2025} survey the transition from TinyML to what they call \textit{tiny deep learning}, the deployment of deep neural networks on microcontrollers, covering architectures, hardware, optimization techniques, and software toolchains. They consider MLPerf Tiny a useful starting point and suggest extending it to domains such as natural language understanding and multimodal sensor fusion. \citet{Le2026} review compression and deployment techniques for efficient neural networks on ultra-low-power microcontrollers and present results from version 1.2 of the benchmark. They credit MLPerf Tiny with standardizing the evaluation of latency and energy, and point to on-device preprocessing and end-to-end metrics as aspects that TinyML evaluations in general still need to report more consistently. Both surveys are organized around techniques and platforms, and applications appear as examples rather than as a sample whose distribution is measured.

Taken together, these surveys offer a rich view of the field, recognize benchmarking as a central challenge, and raise questions about the scope of MLPerf Tiny from several angles. \autoref{tab:related} summarizes this comparison and positions this study among them.

\begin{table*}[htbp]
  \caption{Comparison between related surveys and this study.}
  \label{tab:related}
  \footnotesize
  \begin{tabularx}{\linewidth}{>{\raggedright\arraybackslash}p{2.9cm} >{\raggedright\arraybackslash}p{2.7cm} >{\raggedright\arraybackslash}X >{\raggedright\arraybackslash}p{1.35cm} >{\raggedright\arraybackslash}p{1.45cm} >{\raggedright\arraybackslash}X}
    \toprule
    Survey & Selection method & Main scope & Counts workloads & Compares with MLPerf Tiny & Benchmarking issues discussed\\
    \midrule
    \citet{HanSiebert2022} & PRISMA, 47 studies (2019--2021) & Hardware, frameworks, datasets, use cases, models & Yes (use cases) & No & --\\
    \citet{Ray2022} & Narrative & Tools, enablers, frameworks & No & No & Stability; new workloads; streaming, preprocessing\\
    \citet{Schizas2022} & Systematic & Benchmarking, boards, frameworks & No & No & Energy, memory, heterogeneity, datasets\\
    \citet{Abadade2023} & Systematic & Applications in four sectors & Partial (smart farming) & No & Early stage (v1.0)\\
    \citet{Capogrosso2024} & PRISMA, 86 studies (2018--2024) & ML techniques & Partial (domains) & No & Benchmarking as an open challenge\\
    \citet{Njor2024} & Narrative & Predictive maintenance & No & Partial (AD) & Miniature-machine dataset (ToyADMOS)\\
    \citet{Somvanshi2025} & Narrative, 200+ sources & Tiny deep learning & No & No & Image and audio focus\\
    \citet{Han2026} & Bibliometric, 392 publications (2020--2024) & Research trends and topics & No & No & --\\
    \citet{Le2026} & Narrative & Efficient networks, compression & No & No & On-device preprocessing; end-to-end metrics\\
    \midrule
    This study & Systematic mapping, 266 studies (2021--2026) & Workloads, architectures, and their benchmark coverage & Yes & Yes, per dimension & Collected (\autoref{sec:res-rq6})\\
    \bottomrule
  \end{tabularx}
\end{table*}

As \autoref{tab:related} shows, most of these surveys discuss the challenges of benchmarking TinyML or the scope of MLPerf Tiny, but only one counts the use cases of the literature as a whole, and none compares the workloads studied in the literature with those of the suite; the closest is the review of \citet{Njor2024}, which discusses only the anomaly detection workload. This study takes this complementary perspective: it uses the workload as the unit of analysis and compares the recent literature with MLPerf Tiny dimension by dimension.
\section{Methodology}
\label{sec:methodology}

According to \citet{Petersen2015}, systematic mapping studies give an overview of a research area by classifying the published studies and counting the contributions in each category, whereas systematic reviews synthesize evidence on a specific question and weigh its strength. Our goal fits the first type. We characterize the workloads studied in the TinyML literature and compare them with those of the field's standard benchmark suite, rather than assessing the effectiveness of a technique. We therefore conducted a systematic mapping study.

Our protocol adapts the guidelines for systematic mapping studies of \citet{Petersen2015}, complemented by the guidelines for systematic literature reviews of \citet{kitchenham2007}, and follows their three phases of planning, conducting, and reporting. In the planning phase, we defined the research questions (\autoref{sec:rqs}), the search strategy (\autoref{sec:search}), the sample selection (\autoref{sec:selection}), the eligibility criteria (\autoref{sec:criteria}), and the data extraction form (\autoref{sec:extraction}). In the conducting phase, we ran the search, selected the sample, assessed eligibility, and extracted the data (\autoref{sec:validation}). \autoref{sec:analysis} describes the analysis procedures, \autoref{sec:threats} discusses the threats to validity, and \autoref{sec:results} presents the results. The protocol, the records collected at each step, the extraction records, and the scripts that compute every number reported in this paper are available in a public repository, which we refer to as the supplementary material.\footnote{\url{https://github.com/camilyeschiabel/tinyml_mapping}} Studies of the sample are cited by their identifiers in the supplementary material, formed by the letter S and a number (for example, S25), so that the reference list is not extended by the 266 sampled studies.


\subsection{Research Questions}
\label{sec:rqs}

The main research question of this study is: \textit{Which machine learning applications and architectures are of greatest current interest in TinyML, and to what extent are they covered by the field's standard benchmark suite, MLPerf Tiny?} We broke this question down into the more specific research questions (RQs) in \autoref{tab:rqs}. RQ1 and RQ2 characterize the publications and how many of them meet our definition of TinyML, RQ3 to RQ5 characterize the workloads, models, and hardware of the studies that implement models, RQ6 examines the use of MLPerf Tiny, and RQ7 examines the applications pointed to by surveys and theoretical studies. Since the RQs concern different kinds of studies, each of them considers a different part of the sample, as explained in \autoref{sec:criteria}.

\begin{table}[htbp]
  \caption{Research questions.}
  \label{tab:rqs}
  \small
  \begin{tabular}{@{}l p{0.9\linewidth}@{}}
    \toprule
    RQ & Question \\
    \midrule
    RQ1 & How are the studies distributed by publication year, study type, and venue? \\
    RQ2 & How many studies meet the operational definition of TinyML adopted in this study (\autoref{sec:criteria}), and for what reasons do the others not meet it? \\
    RQ3 & Which workloads and datasets do the studies investigate, and to what extent does MLPerf Tiny cover them? \\
    RQ4 & Which ML architectures and learning paradigms do the studies use, and how do they differ from those in MLPerf Tiny? \\
    RQ5 & Which hardware platforms do the studies use, and which resources (numeric format, model size, memory, latency, energy, runtime, and on-device preprocessing) do they report? \\
    RQ6 & How many studies mention or use MLPerf Tiny, and which limitations of the benchmark do they report? \\
    RQ7 & Which applications do surveys and theoretical studies point to, and which of them have already been implemented by the included studies? \\
    \bottomrule
  \end{tabular}
\end{table}


\subsection{Search Strategy}
\label{sec:search}

We searched three sources, IEEE Xplore, Scopus, and Google Scholar, following the recommendation of \citet[p.~11]{Petersen2015} to combine publisher databases with indexing databases. Since TinyML spans machine learning, embedded systems, and several application domains, each source covers a different part of its literature. IEEE Xplore concentrates much of the work on embedded systems and hardware, Scopus also indexes studies published in application areas such as health, agriculture, and industry, and Google Scholar reaches sources that the other two may not index, such as preprints, the ACM Digital Library, and machine learning venues like NeurIPS and MLSys, where part of the TinyML literature appears, including the paper that introduced MLPerf Tiny \cite{Banbury2021mlperf}.

We considered studies published from 2021, the year MLPerf Tiny was released \cite{Banbury2021mlperf}, to 2026. We ran the searches in IEEE Xplore and Scopus on March 25, 2026, and in Google Scholar from that date until early April 2026, repeating the search during this period to include newly indexed studies. The year 2026 is therefore only partially covered (\autoref{sec:threats}). Some studies were retrieved as early-access versions and were published in their final form after the search date. We used the following search string in all three sources.

\begin{quote}
\small\texttt{("tinyml" OR "tiny machine learning") OR ("machine learning" AND "microcontroller")}
\end{quote}

The first block retrieves studies that describe themselves as TinyML, and the second retrieves studies that apply machine learning on microcontrollers without using that term. We kept the string short so that it could be applied with the same terms in all sources. In each source, we searched all available fields and applied only the publication-year filter. The searches returned 3,067 records in IEEE Xplore, 4,150 in Scopus, and about 17,000 in Google Scholar (an estimate reported by the tool).


\subsection{Sample Selection}
\label{sec:selection}

In order to enable a detailed analysis of each study from its full text and the manual validation of every record, we selected a sample stratified by database and by year, formed by the 20 most cited studies of each year from 2021 to 2026 in each database. This choice is based on three arguments. First, the number of citations is an indication of how influential a study is. Our main question concerns the research that the community produces and cites, so the most influential studies are a relevant sample. Second, stratifying by year keeps the sample from concentrating in older years, which have had more time to receive citations, and ensures that recent studies are included, even those of 2026, which had only a few months to be cited (\autoref{sec:threats}). Third, stratifying by database reduces the dependence on the indexing and ranking rules of a single database and on the publishers it covers best. This approach is in line with \citet{Petersen2015}, who note that, based on previous evaluations of mapping studies, a sample that represents the population well is more important than finding all existing studies.

The selection had two steps. First, we obtained the records from each database, keeping its default ranking and applying no filter other than the publication year. In Scopus, we exported all results as CSV files, for a total of 4,150 records. IEEE Xplore exports at most 1,000 records per query, so we exported the results of each year separately, for a total of 2,838 records. Only 2025 exceeded this limit, and for that year we took the first 1,000 results in the default ranking. Google Scholar does not allow exporting results, so we copied the records manually. For each year, we collected the results on the first 20 pages of the default ranking (about 10 records per page), for a total of 1,201 records. Second, within the records of each database, we sorted the studies by year and by citation count and selected the 20 most cited studies of each year. In Google Scholar, and in IEEE Xplore for 2025, the 20 most cited studies are therefore the most cited among the records collected in the default ranking, not among all results (\autoref{sec:threats}). Citation counts are those reported by each database at the time of collection, so they are not comparable across databases.

This procedure resulted in 360 records (3 databases $\times$ 6 years $\times$ 20 studies). Because the databases index many of the same studies, we removed duplicates by comparing normalized titles (converted to uppercase and reduced to letters only) and then checked the list manually. The manual check found three duplicates that the comparison had missed: a record repeated within Scopus and two titles with additional text in one of the databases. After removing duplicates, 266 unique studies remained, of which 187 were found in only one database, 65 in two, and 14 in all three. In other words, 79 studies (30\%) were found by more than one database. Because duplicates were not replaced by the next most cited studies, the number of unique studies per year varies, from 40 to 50. Older years have fewer unique studies because their most cited studies more often appear in more than one database. When the same study had different publication years in different databases, we used the year of its final publication. For each study, we recorded the database or databases in which it was found, which allows us to compare the composition of the sample across databases (\autoref{sec:analysis}).


\subsection{Eligibility Criteria}
\label{sec:criteria}

We did not screen studies by title and abstract. Instead, we assessed the eligibility of each study from its full text (\autoref{sec:validation}), because the information needed to apply our criteria, such as the hardware on which inference actually runs and the memory footprint of the model, is rarely stated in titles or abstracts and often appears only in the experimental sections. Because the criteria depend on the type of study, we first classified each study by its main contribution:

\begin{description}
  \item[Empirical study] Proposes and evaluates ML models for a specific application, including works that are presented as frameworks but are specific to one application.
  \item[Framework or hardware study] Presents a contribution not tied to a specific application, such as a library, toolchain, accelerator, SoC, platform, or generic benchmark.
  \item[Survey] Reviews the literature.
  \item[Theoretical study] A position paper or a proposal without experiments.
\end{description}

When a study could fit more than one type, we classified it by the main contribution stated by its authors. A study was included if it met the criterion for its type:

\begin{description}
  \item[IC1] \textit{Empirical and framework or hardware studies.} The study develops or evaluates at least one ML model that is tiny, as defined below.
  \item[IC2] \textit{Surveys and theoretical studies.} The study presents at least one concrete application that could be solved with embedded ML, even if it does not implement models, and including surveys from fields outside computing.
\end{description}

IC2 is less strict than IC1 because surveys and theoretical studies serve RQ7, whose goal is to map the applications that these studies point to rather than to assess implementations. Studies that did not meet the criterion for their type were excluded and assigned one main exclusion reason. \autoref{tab:exclusion} lists the reasons. D1 to D3 and D6 describe the ways in which an empirical or framework or hardware study may fail to meet IC1, D4 corresponds to IC2, and D5 and D7 apply to any study.

\begin{table}[htbp]
  \caption{Exclusion reasons and the study types to which they apply.}
  \label{tab:exclusion}
  \footnotesize
  \begin{tabularx}{\linewidth}{l >{\raggedright\arraybackslash}X >{\raggedright\arraybackslash}p{3.5cm}}
    \toprule
    Code & Reason & Applies to\\
    \midrule
    D1 & The model runs only on non-tiny hardware (computer, cloud, single-board computer, GPU, or smartphone), and there is no tiny version. & Empirical; framework or hardware\\
    D2 & The microcontroller only collects, amplifies, converts, or transmits data, and inference runs elsewhere. & Empirical; framework or hardware\\
    D3 & The study does not develop or evaluate an ML model. & Empirical; framework or hardware\\
    D4 & The study presents no idea of an application or workload for embedded ML. & Survey; theoretical\\
    D5 & Out of scope (no relation to embedded ML). & All\\
    D6 & The model is neither deployed on tiny hardware nor designed for an explicit tiny target (evidence level C, defined below). & Empirical; framework or hardware\\
    D7 & Retracted or inaccessible study. & All\\
    \bottomrule
  \end{tabularx}
\end{table}

To apply IC1, we adopted a stricter definition of TinyML than the broader uses discussed in \autoref{sec:background}. Under this definition, tiny hardware includes microcontrollers and low-power SoCs without a memory management unit and without a general-purpose operating system (such as Linux or Android), with power consumption in the milliwatt range and typically at most 1 to 2~MB of on-chip SRAM, although non-volatile memory may be larger. This definition follows the hardware-based characterizations of TinyML by \citet{Warden2019} and \citet{Banbury2021benchmarking, Banbury2021mlperf}, who place it on microcontroller-class devices with milliwatt-level power budgets and memory two orders of magnitude smaller than that of smartphones, and its memory limit admits the larger on-chip memories of recent microcontrollers \cite{Millar2025}. In hybrid platforms, what counts is the core where inference runs, and MCU-class systems that use a large external memory only for auxiliary data were accepted as borderline cases. Using GPUs or computers for training, model selection, or data acquisition does not count as inference on non-tiny hardware.

Many studies design a model for microcontrollers but evaluate it only in simulation or on a workstation, so deployment alone would exclude part of the TinyML literature, while the intention alone would admit studies with no concrete target. We therefore classified the evidence that a model is tiny into three levels:

\begin{description}
  \item[Level A (deployed)] The model runs on tiny hardware in the experiments of the study.
  \item[Level B (explicit target)] The model is not deployed, but the study designs it for tiny hardware and states an explicit target: it names a microcontroller, SoC, or board, gives numeric memory, processing, or energy limits compatible with microcontrollers, or reports a model footprint (RAM, flash, or number of parameters) compatible with these platforms.
  \item[Level C (no evidence)] The study neither deploys the model on tiny hardware nor states an explicit target. Generic expressions, such as ``IoT devices'' or ``low computational cost'', are not enough to reach level B.
\end{description}

\begin{figure}[htbp]
  \centering
  \includegraphics[width=0.9\linewidth]{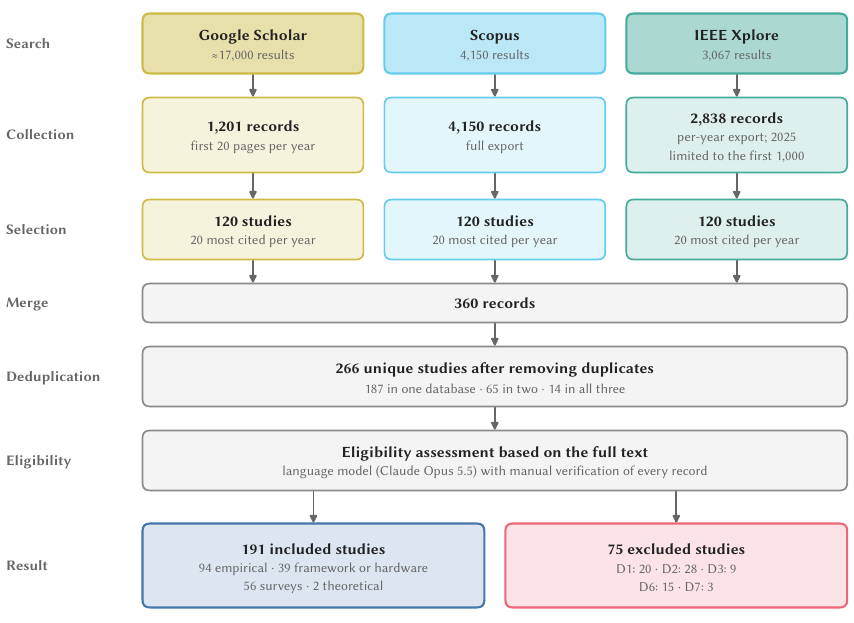}
  \caption{Selection process and number of studies at each step. Colors identify the databases, as in \autoref{fig:overlap}; exclusion reasons are defined in \autoref{tab:exclusion}.}
  \Description{Flowchart with one row per step. Search: Google Scholar returned about 17,000 results, Scopus 4,150, and IEEE Xplore 3,067. Collection: 1,201 Google Scholar records from the first 20 pages per year, a full Scopus export of 4,150 records, and 2,838 IEEE Xplore records exported by year, with 2025 limited to the first 1,000. Selection: 120 studies from each database, the 20 most cited per year. Merge: 360 records. Deduplication: 266 unique studies, 187 found in one database, 65 in two, and 14 in all three, with one study repeated within Scopus. Eligibility: full-text assessment with a language model, Claude Opus 5.5, and manual verification of every record. Result: 191 included studies (94 empirical, 39 framework or hardware, 56 surveys, and 2 theoretical) and 75 excluded studies (20 for reason D1, 28 for D2, 9 for D3, 15 for D6, and 3 for D7).}
  \label{fig:selection}
\end{figure}

A model is tiny when its evidence reaches level A or B. Studies at level C were excluded with reason D6. We did not exclude studies based on quality assessment, which is not required in mapping studies \cite{Petersen2015}, nor non-peer-reviewed material, such as preprints, which Google Scholar returns, since highly cited preprints are part of what the TinyML community produces and cites. In the final sample, only one included study is a preprint without a peer-reviewed version. Applying these criteria to the 266 sampled studies, we included 191 and excluded 75. \autoref{fig:selection} summarizes the whole process, from the search to the final sample.

The criteria also determine the studies considered in each RQ. \emph{Sampled studies} are all 266 studies of the stratified sample, and \emph{included studies} are the 191 that meet the criterion for their type. RQ1 considers all sampled studies, and RQ2 considers the sampled empirical and framework or hardware studies, since it asks how many of them meet IC1. RQ3 to RQ5 consider the included empirical and framework or hardware studies, RQ6 considers all included studies, and RQ7 considers the included surveys and theoretical studies.


\subsection{Data Extraction}
\label{sec:extraction}

Data extraction produces one structured record per study. The fields are organized in eight blocks: identification (A), study type and eligibility (B), relation to MLPerf Tiny (C), workload (D), architecture and learning paradigm (E), models, datasets, and hardware (F), hardware characterization (G), and relevance, including the workload ideas of surveys and theoretical studies (H). The supplementary material contains the full form, with the possible values of each field and the RQs it answers. The source database, venue, publisher, and peer-review status come from the records collected during the search, and all other fields come from the full text of each study, including its tables. For excluded studies, only identification and eligibility were extracted.

A workload is an application with an identifiable dataset or goal. Most included studies address one or two workloads, while others evaluate a model or a tool on several datasets. To keep each record reviewable, the form records up to six workloads per study, a limit reached only by five framework or hardware studies that evaluate several benchmarks (\autoref{sec:threats}). Microbenchmarks of isolated layers or kernels are not considered workloads. All other fields are filled once per study.

Each workload receives a code from a workload catalog (\autoref{sec:analysis}), chosen by task, data type, and domain. When no code fits, a new code with the prefix \texttt{NEW:} is created instead of forcing an unsuitable category. Each workload is also described by its data type, sensor source, task, and domain. The data type refers to the raw input of the system, not to the features used by the model. For example, accelerometer, ECG, EEG, or vibration signals are time series even when the model receives extracted features, and tabular data are attributes without temporal order, such as network traffic features or soil properties.

For models, datasets, and hardware, we record all architecture families present in the solution and the learning paradigm, which may combine several paradigms. We list up to five main models per study, limited to those implemented for TinyML or deployed on tiny hardware, and excluding baselines and models run only outside a TinyML context. Model names follow a standardized scheme, keeping names given by the authors. Datasets are recorded by their official names. The label ``own dataset'' is used only for studies that create one, so public datasets keep their names even when published by the same authors. The recorded hardware is the one actually used in the experiments or in deployment. When only the processor core is reported, this is noted, and models that were only proposed, simulated, or evaluated in a development environment are kept separate from those deployed on real hardware.

For the hardware resources of empirical and framework or hardware studies, we record only values reported in the text, without estimates of our own, namely numeric format, model size, peak RAM (memory used during execution, not the capacity of the device), latency, and energy. Each value is recorded with its unit, scope (layer, model, or full application cycle), platform, and whether it was measured or estimated by a tool or calculation, so that values referring to different parts of the processing are not compared. We also record the runtime, the preprocessing run on the device, and whether it is included in the reported latency and energy, since leaving it out gives an incomplete view of the cost of a workload. For surveys and theoretical studies, we record instead up to five concrete workload ideas, each described by application, data type, domain, and location in the text.

Regarding MLPerf Tiny, we separate mentioning the benchmark from using it. A mention is a reference to the benchmark by name in the body of the text, in any spelling variant (e.g., ``MLPerf Tiny'', ``TinyMLPerf'', ``TinyML Perf'', or ``MLCommons Tiny''). Mentions found only in the reference list, generic references to MLPerf, and descriptions that do not name the benchmark do not count. A use is an explicit statement that a workload of the suite was run or evaluated, and we record which workloads were involved. Using a dataset that is also part of the benchmark is not enough. We also record the limitations that the authors attribute to MLPerf Tiny, classified as task scope, energy and latency measurement, preprocessing and streaming, maturity and evolution, or other. As reference, we use the workloads of MLPerf Tiny v1.3 presented in \autoref{sec:bg-mlperf}.

The extraction follows a set of traceability rules. Missing information receives a standard marker, and closed fields accept only the predefined options, with ``other'' justified in a notes field when none applies. When text and tables disagree, the table is used and the disagreement is recorded. Every decision on eligibility and on MLPerf Tiny, including the exclusion reason, is supported by a literal excerpt of up to 25 words, with the section or page where it appears.


\subsection{Extraction Procedure and Verification}
\label{sec:validation}

Eligibility assessment and data extraction were done with the support of language models accessed through their web chat interfaces, and every record was verified manually. They were done in two rounds. The first round served only to build the workload catalog used by the second, and all results reported in this paper come from the second round.

In the first round, between April and May 2026, we ran a preliminary version of the protocol, without a closed list of workloads, with the DeepSeek web chat and its DeepThink (reasoning) mode enabled. The model behind the web chat changed during this period, from DeepSeek-V3.2 to the DeepSeek-V4 preview on April 24, 2026, so this round used both. The model described the main workload of each study in free text, and we grouped these descriptions into the catalog (\autoref{sec:analysis}). The records of this round were only partially kept: those that remain describe the application of 130 of the 133 included empirical and framework or hardware studies. In the second round, between June and July 2026, we ran the final protocol, with the closed catalog, on all studies with Claude Opus~5.5 (Anthropic), with the medium effort setting and otherwise default settings. When no code of the catalog matched a workload, the model created a new code.

In both rounds, the protocol was written in Portuguese, the native language of the authors, and the models returned their records in Portuguese. After the review, we translated the final records into English manually. The supplementary material includes the original protocol, its English translation, and the correspondence between the original codes and the terms used in this paper.

For each study, the model received the full text in PDF and the protocol, and returned one structured record. Studies whose tables or figures could not be read from the PDF text were processed again with the rendered pages of the document.

Between August and September 2026, the records were verified. First, a script checked whether each literal excerpt appears in the text of the corresponding study, allowing for differences in hyphenation and line breaks. The 119 evidence fields of the available studies contain 127 literal excerpts, since some fields quote two passages. Of these 127 excerpts, 123 were found automatically. We checked the remaining four manually. Three were literal but split by page breaks or line numbers in the PDF text, and one had been edited by the model and was corrected to match the text of the study. We also checked the consistency of the records, such as values outside the closed lists and contradictions between related fields, and verified the year and venue of each study against the publisher records. Then, every record was reviewed manually, one by one.

In this review, we gave particular attention to the records in which the study mentions MLPerf Tiny, uses one of its workloads, or reports a limitation of the benchmark, since these records are the basis of RQ6. We also checked with particular care the study type of studies that propose general techniques, such as neural architecture search or quantization, or whose type did not clearly match the options of the protocol. Finally, we checked the exclusion of surveys and theoretical studies, to make sure that none was excluded only for being a survey (none was). When the review disagreed with the model, the human decision prevailed. The authors take responsibility for all extracted data.

To measure how much the manual review changed the output of the model, we compared the records of the model with the final records in the 23 closed fields of the protocol, for the 263 studies that the model extracted (the three D7 studies were not extracted), after translating the original codes and normalizing formatting differences that do not change the content. Of the 2,949 filled cells, 7 (0.2\%) were changed: three in the numeric format, and one each in the workload code, the architecture family, the runtime, and whether preprocessing is included in the reported measurements. Six of these changes were made in the manual review; the change in the architecture family comes from the later check of the model field described below. The review kept all 263 eligibility decisions of the model, and no field related to MLPerf Tiny was changed. One study (S224) was extracted a second time because the wrong PDF had been given to the model, and the comparison uses the second extraction.

During the analysis of RQ7, we found that the model had recorded the data type of 41 of the 283 workload ideas as ``other''. We checked these ideas in the studies and recoded them with the same rule used for the workloads. Of the 41 ideas, 24 were assigned a data type stated or determined by the application, 5 remained as other, 10 were marked as unspecified because the study does not state the data type, and 2 were removed because they describe system techniques rather than applications. This correction is reported separately from the comparison above, which covers only the closed fields.

While preparing the analysis, we also checked the dataset and model fields of the included studies against their full texts. Two studies recorded as using MNIST use the 8$\times$8 handwritten digits dataset (64 features), one study used a six-keyword subset of Speech Commands whose source had been recorded as unnamed, and two studies listed datasets that were used only on non-tiny hardware. In the model field, four studies recorded reference models of MLPerf Tiny under other names, such as ``MLPerf Tiny KWS model'' for the DS-CNN; one of them evaluates the four reference models of the suite but had recorded them only as a MobileNet, so its architecture families also lacked the autoencoder. One study recorded a dense network designed by its authors under the name TinyML. We corrected the records of these ten studies, and each correction is documented in the notes field of the record. Of these corrections, only the one in the architecture family concerns a closed field, so it is the only one included in the comparison above.


\subsection{Analysis and Classification}
\label{sec:analysis}

For the topic-independent classification, we used the four study types defined in \autoref{sec:criteria} (empirical, framework or hardware, survey, and theoretical) instead of the research types recommended by \citet{Petersen2015}. Our types determine which eligibility criteria apply to each study, and they are simpler to apply consistently. We also classified studies by publication year, using the year of the final publication, and by venue.

We built the workload catalog from the free-text descriptions of the first extraction round (\autoref{sec:validation}), in a process similar to the keywording approach of \citet{Petersen2015}. We grouped these descriptions into workload codes, using task, data type, and domain as criteria, and kept the five workloads of MLPerf Tiny as separate codes. Of the 219 workloads extracted from the included empirical and framework or hardware studies in the second round, 18 (8\%), from 15 studies, received a new code. Since none of these codes appears more than once, we report them together as workloads outside the catalog.

We compared the included empirical and framework or hardware studies with the five workloads of MLPerf Tiny (\autoref{tab:mlperf}) along four separate dimensions. For the combination of data type and task, the comparison is made per workload. A workload is \textit{represented} in the suite when its pair matches one of the pairs of MLPerf Tiny, namely audio and multiclass classification (KWS), image and binary classification (VWW), image and multiclass classification (IC), audio and anomaly detection (AD), and audio and binary classification (STRM). Since datasets, architectures, and learning paradigms are recorded per study, these dimensions are compared per study. Before counting datasets, we mapped each name to a canonical dataset: spelling variants and subsets derived from a dataset are counted under the parent dataset (for example, the two-class CIFAR2 under CIFAR-10), and datasets used only to pre-train a backbone are not counted. We report which studies use the datasets of the suite, which use architecture families other than CNNs, dense networks, and autoencoders, and which use paradigms other than offline inference. Transfer learning and neural architecture search, which happen during training outside the device, are reported separately. Reporting the dimensions separately shows whether a study differs from the suite in the task it solves, in the data it uses, or in the model and training approach. We computed these comparisons by script from the extracted fields.

For the other research questions, the analysis is descriptive. For RQ2, we report how many of the sampled empirical and framework or hardware studies meet the TinyML criteria, by evidence level, and the reasons why the others were excluded. For RQ5, we report how many studies report each resource, such as latency, energy, and peak RAM, and we compare values only when they were measured over the same scope, for example the model alone or the full application cycle. Since studies report their hardware as boards, part numbers, or processor cores, we infer the processor core and the platform of each study from any of these by rules that are part of the scripts, and we publish the result for each study. For RQ6, we report how many studies mention MLPerf Tiny, use one of its workloads, or report limitations, by category of limitation. Since surveys and theoretical studies do not run benchmarks, the numbers of RQ6 are always given by study type. For RQ7, we group the workload ideas by data type and domain and compare them with the workloads of the included empirical and framework or hardware studies, to identify which applications pointed to by these studies are already implemented and which remain open. Ideas whose data type is not stated in the study are reported as unspecified and left out of this comparison.

The evidence for the candidate workloads derived in the discussion (\autoref{sec:extended-suite}) is computed in the same way. A script groups the workload codes into candidate items and counts, for each item, its workloads and studies, the studies that deploy on tiny hardware, and the model families, learning paradigms, datasets, and platforms that these studies use.

Finally, since we recorded the source database of each study, we compared the databases in terms of eligibility rate, distribution of study types, and publishers. In these comparisons, each study is counted in every database in which it was found, so that each database keeps its full sample (120 studies in Google Scholar and IEEE Xplore, and 119 in Scopus, which had one record repeated within it). The overlap between databases is reported separately, with each study assigned to exactly one combination of databases. Differences between databases are reported as findings, and they inform the discussion of selection bias (\autoref{sec:threats}). Workload-level results (RQ3) count workloads, and study-level results count studies, and each table and figure states which unit it uses.
\section{Results}
\label{sec:results}

This section presents the results of the mapping for the seven research questions and closes with a summary of the main findings. Each subsection states its unit of analysis, studies or workloads, and the total to which its numbers refer. This section reports the data; their interpretation is left to \autoref{sec:discussion}.

\subsection{Publication Characteristics (RQ1)}
\label{sec:res-rq1}

\begin{figure}[htbp]
    \centering
    \begin{minipage}{0.58\linewidth}
        \centering
        \includegraphics[width=\linewidth]{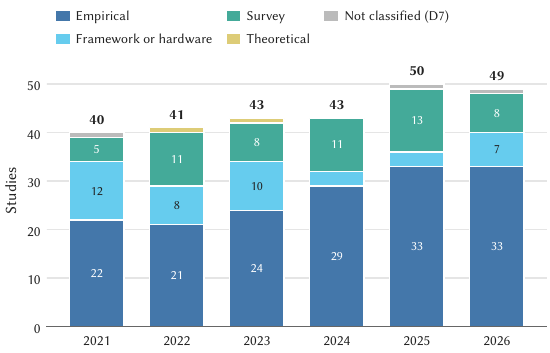}
        \caption{Number of sampled studies per year and study type (2021--2026). Numbers above the bars indicate the annual total.}
        \Description{Stacked bar chart of the 266 sampled studies per year from 2021 to 2026, by study type. Empirical studies are the largest group in every year and grow from 22 in 2021 to 33 in 2025 and 2026. Framework or hardware studies fall from 12 in 2021 to 3 in 2024 and 2025 and rise to 7 in 2026. Surveys vary between 5 and 13 per year, theoretical studies are rare, and three studies are not classified under criterion D7.}
        \label{fig:years}
    \end{minipage}\hfill
    \begin{minipage}{0.35\linewidth}
        \centering
        \includegraphics[width=\linewidth]{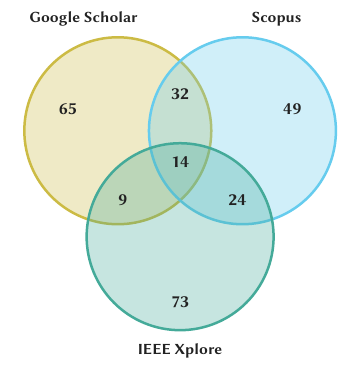}
        \caption{Overlap of the 266 studies across the three databases.}
        \Description{Venn diagram of the three databases: 65 studies only in Google Scholar, 49 only in Scopus, 73 only in IEEE Xplore, 32 in Google Scholar and Scopus, 9 in Google Scholar and IEEE Xplore, 24 in Scopus and IEEE Xplore, and 14 in all three.}
        \label{fig:overlap}
    \end{minipage}
\end{figure}

This subsection addresses RQ1, which asks how the 266 sampled studies are distributed by publication year, study type, and venue. \autoref{fig:years} shows the number of studies per year by study type, and \autoref{fig:overlap} shows how the studies overlap across the three databases.

Empirical studies form the largest group in every year, growing from 22 in 2021 to 33 in 2025 and 2026, while framework or hardware studies decrease from 12 in 2021 to 3 in 2024 and 2025 and rise to 7 in 2026. Since the sample takes the most cited studies of each year and database, these counts describe the composition of the sample in each year, not the growth of each type in the field, and 2026 is only partially covered (\autoref{sec:search}). Surveys vary between 5 and 13 studies per year, theoretical studies are rare, and the three studies excluded under criterion D7 received no study type.

Most studies appear in only one database (187 studies): 73 in IEEE Xplore, 65 in Google Scholar, and 49 in Scopus. Another 65 studies appear in two databases, and 14 appear in all three. The databases also differ in the study types they return. IEEE Xplore contributes the most framework or hardware studies (27 of 120), and 118 of its 120 studies are IEEE publications, while Scopus contributes the most surveys (41 of 119). The inclusion rate, however, is similar across the three: 78\% in Google Scholar, 75\% in Scopus, and 73\% in IEEE Xplore.

Across the sample, the most frequent publishers are IEEE (131 studies, 49\%), Elsevier (42, 16\%), and MDPI (40, 15\%), and the most frequent venues are \textit{IEEE Access} (27 studies), \textit{Sensors} (19), the \textit{IEEE Internet of Things Journal} (17), and the \textit{IEEE Sensors Journal} (13). The full breakdown by database and venue is available in the supplementary material.

\subsection{TinyML Adherence (RQ2)}
\label{sec:res-rq2}

\begin{figure}[htbp]
    \centering
    \includegraphics[width=0.6\linewidth]{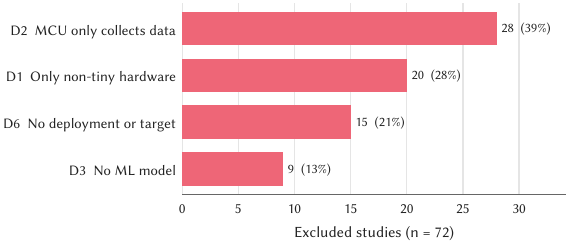}
    \caption{Exclusion reasons for the 72 empirical and framework or hardware studies that did not meet the TinyML criteria. D2 (the microcontroller only collects data) is the most frequent reason (28 studies, 39\%), followed by D1 (20, 28\%), D6 (15, 21\%), and D3 (9, 13\%).}
    \Description{Horizontal bar chart of exclusion reasons: D2 28 studies, D1 20, D6 15, D3 9.}
    \label{fig:exclusion}
\end{figure}

This subsection addresses RQ2, which asks how many studies meet the operational definition of TinyML (\autoref{sec:criteria}) and why the others were excluded. Results are reported per study, for the 205 sampled empirical and framework or hardware studies; the three studies excluded under criterion D7 are not counted, because they received no study type. Of these 205 studies, 133 (65\%) were included: 118 deploy their models on tiny hardware (evidence level A), and 15 state an explicit tiny target (evidence level B). The other 72 studies (35\%) were excluded, and \autoref{fig:exclusion} shows the reasons.

The most frequent reason is D2, with 28 studies (39\% of the excluded studies), in which the microcontroller collects or transmits data and inference runs on another device. In S33, for example, the sensor data of an irrigation system are sent over NB-IoT to a cloud server, where they are analyzed with machine learning. Next is D1, with 20 studies (28\%), in which the model runs only on non-tiny hardware, such as the Raspberry Pi board that analyzes the images in S13 or the Android phone that runs the face recognition model in S44. D6 follows, with 15 studies (21\%) that have neither a deployment nor an explicit tiny target; S9, for example, proposes a compression algorithm described as TinyML and leaves its evaluation on an embedded device to future work. The least frequent reason is D3, with 9 studies (13\%) that do not develop or evaluate an ML model, such as the smart shoe for blind people in S20, which mentions machine learning as future work. About one third of the empirical and framework or hardware studies returned by the search therefore do not meet the hardware-based definition adopted in this study.

\subsection{Workloads and Datasets (RQ3)}
\label{sec:res-rq3}

This subsection addresses RQ3, which asks which workloads and datasets the studies investigate and to what extent MLPerf Tiny covers them. Results are reported per workload for workload codes, data types, tasks, and domains, and per study for datasets. We extracted 219 workloads from the 133 included empirical and framework or hardware studies. Of these, 18 (8\%), from 15 studies, received a new code because no catalog code matched; since none of these codes appears more than once, we report them together as workloads outside the catalog. \autoref{tab:workloads} lists the most frequent workload codes and how many of their workloads match a pair of data type and task of the suite.

\begin{table}[htbp]
  \caption{Most frequent workload codes in the included empirical and framework or hardware studies (n = 219 workloads). The last column shows how many of these workloads have a pair of data type and task in MLPerf Tiny. The full catalog, including the 18 workloads outside it, is in the supplementary material.}
  \label{tab:workloads}
  \footnotesize
  \begin{tabular}{llrr}
    \toprule
    Code & Workload & Workloads & With a suite pair\\
    \midrule
    IC & Generic image classification & 25 & 25\\
    KWS & Keyword spotting & 16 & 16\\
    VWW & Visual wake words (person detection) & 13 & 13\\
    DIG & Handwritten digits and characters & 12 & 12\\
    HAR & Human activity recognition (IMU) & 9 & 0\\
    ECG & ECG classification & 8 & 0\\
    IDS & Network intrusion detection & 8 & 0\\
    AD & Anomaly detection in machine sounds & 7 & 7\\
    GEST\_IMU & Gestures, signs, and air-writing (IMU) & 7 & 0\\
    VIB & Vibration anomalies & 6 & 0\\
    OD & Object and face detection & 6 & 0\\
    TAB & Generic tabular classification & 6 & 0\\
    \bottomrule
  \end{tabular}
\end{table}

The four most frequent codes are image and audio classification tasks of the kind that MLPerf Tiny includes: generic image classification, keyword spotting, visual wake words, and handwritten digits, which together account for 66 of the 219 workloads (30\%). These workloads come almost entirely from framework or hardware studies (60 of the 66), while empirical studies contribute only 6. These codes are followed by codes based on sensor data, such as human activity recognition, ECG classification, and network intrusion detection.

Image is the most frequent data type (76 workloads), followed by time series (73), audio (28), and tabular data (27); RF or radar signals, multimodal data, and other data types appear in 15 workloads together. Most workloads are classification tasks, with about 112 multiclass and 55 binary classification workloads, followed by regression or forecasting (26) and anomaly detection (15).\footnote{A workload with more than one task or data type is split equally between them, which gives fractional counts; we round them in the text.} Each workload was also assigned one domain from the closed list of the protocol (\autoref{sec:extraction}). The most frequent domain is generic (82 workloads, 37\%), which the protocol uses for workloads not tied to an application, mostly on standard datasets such as CIFAR-10 or Speech Commands; 74 of these 82 workloads come from framework or hardware studies. The generic domain is followed by health (26, 12\%), industry (26, 12\%), wearables (25, 11\%), and agriculture and environment (21, 10\%). The full distribution of domains is available in the supplementary material.

\begin{figure}[htbp]
    \centering
    \begin{minipage}{0.48\linewidth}
        \centering
        \includegraphics[width=\linewidth]{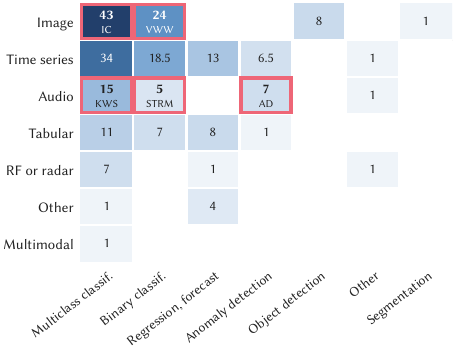}
        \caption{Workloads by data type and task (n = 219). Outlined cells are the five pairs of MLPerf Tiny, labeled with the name of the corresponding workload. A workload with more than one data type or task is split equally between the cells, which gives fractional values.}
        \Description{Heatmap of the 219 workloads by data type and task. The five MLPerf Tiny pairs are outlined: image and multiclass classification (43), image and binary classification (24), audio and multiclass classification (15), audio and binary classification (5), and audio and anomaly detection (7). Time series has 73 workloads and no outlined cell.}
        \label{fig:datatype_task}
    \end{minipage}\hfill
    \begin{minipage}{0.48\linewidth}
        \centering
        \includegraphics[width=\linewidth]{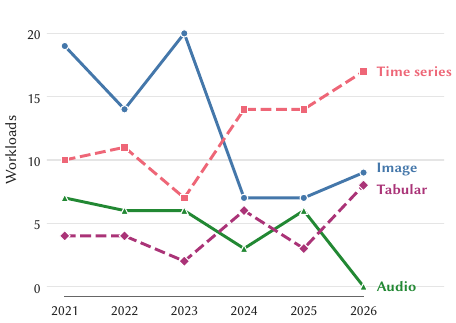}
        \caption{Workloads per year, by data type (2021--2026). Time series workloads grow from 10 in 2021 to 17 in 2026, while image workloads become less frequent from 2024 on.}
        \Description{Line chart of workloads per year from 2021 to 2026 for four data types: image, time series, audio, and tabular. Time series workloads grow from 10 in 2021 to 17 in 2026, with a drop to 7 in 2023. Image workloads fall from 19 in 2021 to between 7 and 9 from 2024 on, and audio workloads vary between 3 and 7 until 2025, with none in 2026.}
        \label{fig:datatype_year}
    \end{minipage}
\end{figure}

\autoref{fig:datatype_task} compares the workloads with the five pairs of data type and task of MLPerf Tiny, which are outlined in the heatmap, and \autoref{fig:datatype_year} shows how the main data types change over the years. Of the 219 workloads, 94 (43\%) have a pair of data type and task that matches one of the pairs of the suite, and 125 (57\%) do not. Among the workloads that match, 43 are image and multiclass classification (IC), 24 image and binary classification (VWW), 15 audio and multiclass classification (KWS), 7 audio and anomaly detection (AD), and 5 audio and binary classification (STRM). Time series, with 73 workloads, is the largest data type without a counterpart in the suite, and its share of the workloads of each year rises from 24\% in 2021 to 47\% in 2024 and 2026, although it drops to 17\% in 2023. Since the pair criterion ignores the dataset, the input size, and the number of classes, the 43\% is an upper bound of the coverage of the suite.

Coverage differs between study types. In framework or hardware studies, 67 of the 109 workloads (61\%) match a pair of the suite, and 29 of the 39 studies (74\%) have at least one such workload. In empirical studies, 27 of the 110 workloads (25\%) match a pair of the suite, and 22 of the 94 studies (23\%) have at least one such workload. Time series account for 57 of the 110 workloads of empirical studies and for 16 of the 109 workloads of framework or hardware studies.

Datasets show the same pattern. Each study is counted once, after mapping the dataset names to canonical names (\autoref{sec:analysis}). In total, 18 of the 133 studies (14\%) use at least one dataset of the suite, 16 of them framework or hardware studies, and 5 studies (4\%) use only datasets of the suite; no study uses MUSAN. The most frequent datasets are CIFAR-10 (12 studies), ImageNet and Visual Wake Words (10 each), Google Speech Commands (9), MNIST and the MIT-BIH Arrhythmia Database (6 each), and UCI-HAR (5). A total of 54 studies (41\%) create their own dataset.

\subsection{Models and Learning Paradigms (RQ4)}
\label{sec:res-rq4}

\begin{figure}[htbp]
    \centering
    \includegraphics[width=1\linewidth]{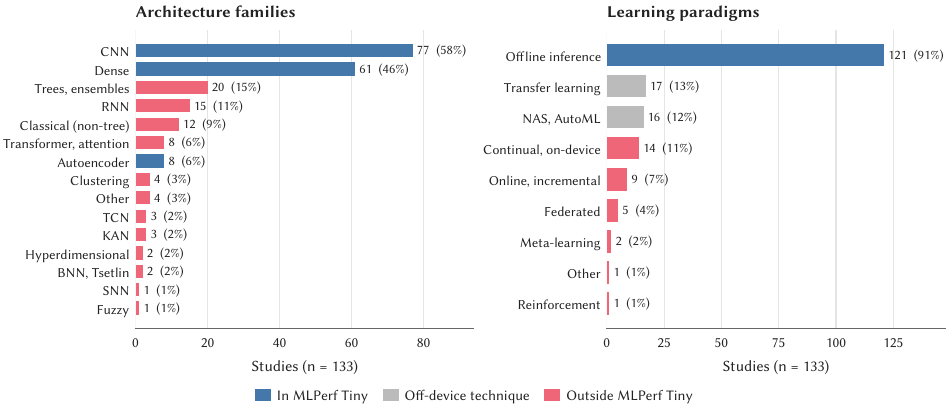}
    \caption{Architecture families (left) and learning paradigms (right) used in the 133 included empirical and framework or hardware studies. Bars are colored by relation to MLPerf Tiny: families and paradigms in the suite (blue), off-device techniques (grey), and those outside the suite (red). A study may use more than one family or paradigm, so percentages do not sum to 100\%.}
    \Description{Two horizontal bar charts of the 133 included studies. On the left, architecture families: CNN in 77 studies, dense networks in 61, trees and ensembles in 20, RNN in 15, non-tree classical models in 12, transformers and attention in 8, autoencoders in 8, and other families in 1 to 4 studies each. CNN, dense networks, and autoencoders are the families in MLPerf Tiny. On the right, learning paradigms: offline inference in 121 studies, transfer learning in 17, NAS or AutoML in 16, continual or on-device adaptation in 14, online or incremental learning in 9, federated learning in 5, meta-learning in 2, and reinforcement learning in 1. Offline inference is the paradigm in MLPerf Tiny, and transfer learning and NAS or AutoML are off-device techniques.}
    \label{fig:models}
\end{figure}

This subsection addresses RQ4, which asks which ML architectures and learning paradigms the studies use and how they differ from those of MLPerf Tiny. Results are reported per study, for the 133 included empirical and framework or hardware studies; since a study may use more than one family or paradigm, the percentages do not sum to 100\%. \autoref{fig:models} shows the architecture families and the learning paradigms, colored by their relation to the suite.

The two most frequent families are also families of the suite: CNNs, used in 77 studies (58\%), and dense networks, used in 61 (46\%). They are followed by trees and ensembles (20 studies, 15\%), RNNs (15, 11\%), non-tree classical models (12, 9\%), transformers and attention (8, 6\%), and autoencoders (8, 6\%); the other families appear in 1 to 4 studies each. A total of 62 studies (47\%) use at least one family outside the suite, whose reference models are CNNs, dense networks, and autoencoders. Most of these studies also differ from the suite in the task they solve: 54 of the 62 have at least one workload without a pair of data type and task in the suite.

At the level of individual models, the most frequent are generic MLPs (29 studies), CNNs designed by the authors (20), and random forests (13). Among named architectures, MobileNetV1 is the most frequent (13 studies), followed by MobileNetV2 (10). Eighteen studies (14\%) use one of the reference models of the suite among their main models. This count does not include baselines, which the extraction form does not record (\autoref{sec:extraction}), so studies that use a reference model only for comparison are not counted.

For learning paradigms, offline inference, the paradigm of the suite, is used in 121 studies (91\%). Transfer learning appears in 17 studies (13\%) and neural architecture search or AutoML in 16 (12\%); we report them separately because they happen during training, outside the device. A total of 19 studies (14\%) train or adapt the model on the device: continual or on-device adaptation in 14 studies, online or incremental learning in 9, federated learning in 5, meta-learning in 2, and reinforcement learning in 1.

\subsection{Hardware and Reported Resources (RQ5)}
\label{sec:res-rq5}

\begin{figure}[htbp]
    \centering
    \includegraphics[width=0.5\linewidth]{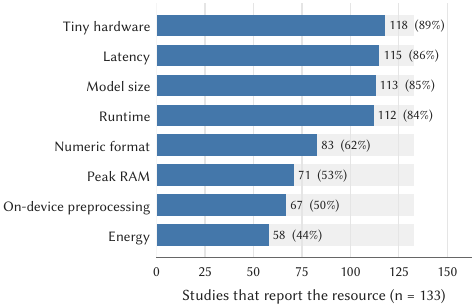}
    \caption{Number of included empirical and framework or hardware studies that report each resource (n = 133). Tiny hardware, latency, model size, and runtime are reported in more than 80\% of the studies, while energy is reported in less than half.}
    \Description{Horizontal bar chart of the 133 included studies. Tiny hardware is reported in 118 studies (89\%), latency in 115 (86\%), model size in 113 (85\%), runtime in 112 (84\%), numeric format in 83 (62\%), peak RAM in 71 (53\%), on-device preprocessing in 67 (50\%), and energy in 58 (44\%).}
    \label{fig:reporting}
\end{figure}

This subsection addresses RQ5, which asks which hardware platforms the studies use and which resources they report. Results are reported per study, for the 133 included empirical and framework or hardware studies. Of the 118 studies that report the tiny hardware they used, 59 use an Arm Cortex-M4 core, 28 an Arm Cortex-M7, 26 an Xtensa-based ESP32 or ESP8266, 14 a RISC-V core (including PULP-based chips such as GAP8 and GAP9), and 13 an Arm Cortex-M0 or M0+; 10 use a dedicated accelerator, ASIC, or FPGA; a study may use more than one platform. A total of 29 studies (22\%) also run inference on non-tiny hardware. \autoref{fig:reporting} shows how many studies report each resource.

Among the 83 studies that report the numeric format, INT8 is the most frequent (46 studies, 55\%), followed by mixed precision (23) and FLOAT32 (10). Among the 112 studies that report the runtime, TensorFlow Lite Micro is the most frequent (54 studies), followed by custom code written by the authors (31), Edge Impulse (14), X-CUBE-AI (7), and CMSIS-NN (7); 36 studies use other runtimes. The 17 studies that use only non-neural models, such as trees and classical methods, run them mostly with other runtimes (7) or with custom code (4).

\subsection{Use of MLPerf Tiny (RQ6)}
\label{sec:res-rq6}

\begin{figure}[htbp]
    \centering
    \includegraphics[width=0.5\linewidth]{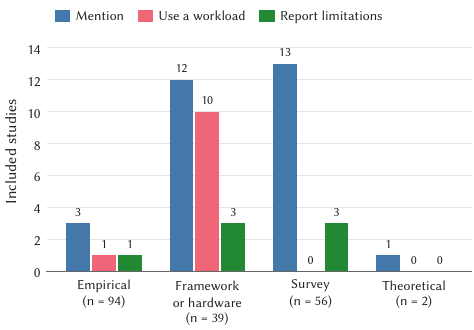}
    \caption{Use of MLPerf Tiny by study type (n = 191). Bars show how many studies mention the benchmark (blue), use one of its workloads (red), or report limitations (green). Framework or hardware studies use the workloads most often (10 of 39), while surveys mention the benchmark (13 of 56) but do not run it.}
    \Description{Grouped bar chart of the 191 included studies by type. Empirical studies (n = 94): 3 mention, 1 uses a workload, 1 reports limitations. Framework or hardware studies (n = 39): 12 mention, 10 use a workload, 3 report limitations. Surveys (n = 56): 13 mention, 0 use a workload, 3 report limitations. Theoretical studies (n = 2): 1 mentions, 0 use a workload, 0 report limitations.}
    \label{fig:mlperf_use}
\end{figure}

This subsection addresses RQ6, which asks how many studies mention or use MLPerf Tiny and which limitations of the benchmark they report. Results are reported per study, for all 191 included studies, and always by study type, since surveys and theoretical studies do not run benchmarks. \autoref{fig:mlperf_use} shows how many studies of each type mention the benchmark, use one of its workloads, and report limitations of it.

The benchmark is used mainly by framework or hardware studies: 12 of the 39 mention it, and 10 (26\%) use at least one of its workloads, one of them being the paper that introduced MLPerf Tiny (S25). Among the 94 empirical studies, 3 mention the benchmark and 1 uses one of its workloads. Surveys mention it in 13 of 56 studies, and the 2 theoretical studies mention it once. The 11 studies that use the benchmark run keyword spotting (7 studies), visual wake words (7), anomaly detection (7), and image classification (6); none runs the streaming wake word workload, the most recent one, added in 2025. Of the 51 studies with at least one workload whose pair of data type and task matches the suite, 11 use the benchmark. These numbers measure the use of the benchmark in the literature, not the official submissions to MLCommons, which are not always published as papers.

\begin{table}[htbp]
  \caption{Limitations of MLPerf Tiny reported by the included studies, with a literal excerpt from each.}
  \label{tab:limitations}
  \footnotesize
  \begin{tabularx}{\linewidth}{l l >{\raggedright\arraybackslash}p{2.6cm} X}
    \toprule
    ID & Type & Category & Excerpt\\
    \midrule
    S25\textsuperscript{a} & Framework or hardware & Task scope; maturity; preprocessing; other & ``This will include new benchmarks that target new applications domains, such as wearables, medical devices, and environmental monitoring.'' (Sec.~8)\\
    S45 & Survey & Maturity; preprocessing and streaming & ``We also notice that the benchmark lacks in the streaming inputs and pre-processing capability'' (Sec.~4.9)\\
    S117 & Empirical & Task scope & ``albeit for data sets other than vibration signals, that are most commonly employed as early warning indicators in predictive maintenance'' (Sec.~1)\\
    S183 & Framework or hardware & Energy and latency; preprocessing; other & ``Energy consumption and latency measurements are always attributed to the inference process; however, they also encompass contributions from pre- and post-inference phases'' (Sec.~II-A)\\
    S190 & Survey & Task scope & ``focusing largely on image and audio tasks while overlooking domains such as natural language understanding and multimodal sensor fusion'' (Sec.~10)\\
    S208 & Framework or hardware & Task scope; other & ``(a fixed set of representative ML tasks)'' (Sec.~2)\\
    S243 & Survey & Preprocessing and streaming & ``other practical aspects of deployment remain less explored'' (Sec.~5.5)\\
    \bottomrule
  \end{tabularx}

  \smallskip
  \raggedright\footnotesize\textsuperscript{a}The paper that introduced MLPerf Tiny; the excerpt describes the authors' own plans to extend the suite.
\end{table}

Seven studies report limitations of MLPerf Tiny, and \autoref{tab:limitations} lists them with a literal excerpt from each. The most frequent categories are the scope of the tasks (4 studies) and preprocessing and streaming (4), followed by other limitations (3), the maturity and evolution of the benchmark (2), and the measurement of energy and latency (1). The limitations concern the focus of the suite on image and audio tasks, data types such as vibration signals that it does not include, and measurements that do not separate inference from preprocessing.

\subsection{Applications Pointed to by Surveys and Theoretical Studies (RQ7)}
\label{sec:res-rq7}

\begin{figure}[htbp]
    \centering
    \includegraphics[width=0.48\linewidth]{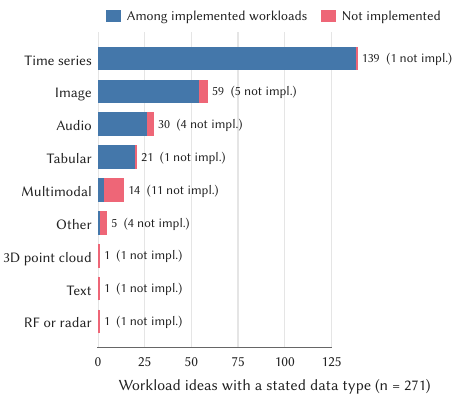}
    \caption{Workload ideas from the 58 included surveys and theoretical studies with a stated data type (n = 271), by data type. Blue segments are ideas whose data type and domain also appear among the implemented workloads (RQ3); red segments are ideas that do not. ``Other'' is a category of the protocol for data types outside its closed list, and every category is shown, even those with a single idea. The 10 ideas with an unspecified data type are not shown.}
    \Description{Horizontal bar chart of the 271 workload ideas with a stated data type. Time series has 139 ideas, 138 with a counterpart among the implemented workloads. Image has 59 ideas, 54 with a counterpart. Audio has 30, 26 with a counterpart. Tabular has 21, 20 with a counterpart. Multimodal has 14, 3 with a counterpart. Other has 5 ideas, 1 with a counterpart, and text, 3D point cloud, and RF or radar have one idea each, without a counterpart.}
    \label{fig:ideas}
\end{figure}

This subsection addresses RQ7, which asks which applications surveys and theoretical studies point to and which of them have already been implemented by the included studies. Results are reported per workload idea. We extracted 281 workload ideas from the 58 included surveys and theoretical studies (56 surveys and 2 theoretical studies), with up to five ideas per study. For 10 ideas, the study does not state the data type, so we left them out of the comparison with the implemented workloads. \autoref{fig:ideas} shows the remaining 271 ideas by data type, split by whether their pair of data type and domain also appears among the workloads implemented by the included empirical and framework or hardware studies (RQ3).

Of the 271 ideas, 242 (89\%) have a counterpart among the implemented workloads. Time series is the largest group, and 138 of its 139 ideas have a counterpart. Of the 29 ideas without a counterpart, 11 are multimodal (out of 14 multimodal ideas), 4 belong to the category other, and 3 are the single ideas based on text, 3D point clouds, and RF or radar signals. Since the pair of data type and domain ignores the task, the sensor, and the model, a counterpart only shows that the literature has implemented a workload with the same data type in the same domain, and the 89\% is an upper bound, like the 43\% of RQ3.

The 29 ideas without a counterpart fall into two groups. In 13 of them, only the domain differs from implemented workloads with the same kind of application, such as image classification of sign language on wearables or the classification of urban sounds. The other 16 ideas have no counterpart among the implemented workloads, and \autoref{tab:ideas} lists them. Of these 16 ideas, 8 fuse data from several sensors, 5 use sensor types that no implemented workload uses, and 3 involve other data or tasks.

\begin{table}[htbp]
  \caption{Applications pointed to by surveys and theoretical studies that have no counterpart among the implemented workloads (16 of the 271 ideas compared). The full list is available in the supplementary material.}
  \label{tab:ideas}
  \footnotesize
  \begin{tabularx}{\linewidth}{>{\raggedright\arraybackslash}p{2.6cm} X l}
    \toprule
    Group & Application & ID\\
    \midrule
    Multimodal fusion & Stroke prediction from wearable pressure, heart-rate, and glucose sensors & S3\\
     & Heart rate from PPG and accelerometer & S59\\
     & Blood pressure from pulse transit time, with ECG and PPG & S237\\
     & Detection of aggressive door slamming with audio and accelerometer & S168\\
     & Door lock with wake word, face, and gesture recognition & S218\\
     & Predictive maintenance with audio, vibration, and thermal data & S125, S190\\
     & Activity and emotion recognition with PPG, EEG, and mmWave radar & S190\\
    \midrule
    New sensor types & Car classification with an event camera & S40\\
     & Object classification with a tactile sensor glove & S59\\
     & Fingerprint detection with a pressure sensor & S243\\
     & LiDAR segmentation for autonomous driving & S60\\
     & Presence detection with UWB radar & S261\\
    \midrule
    Other data or tasks & Keyboard suggestion (text) & S60\\
     & Malware detection from instruction opcodes & S62\\
     & In-sensor gaze estimation & S186\\
    \bottomrule
  \end{tabularx}
\end{table}

\subsection{Summary of Findings}
\label{sec:res-summary}

The results of RQ2 to RQ6 lead to the seven main findings of the mapping, numbered F1 to F7 in \autoref{tab:summary} together with the evidence that supports each one and the RQ from which it comes. The findings fall into three groups. F1 concerns which of the studies returned by the search meet the definition of TinyML adopted in this study. F2 to F5 describe where the workloads, datasets, architectures, and learning paradigms of the included studies differ from those of MLPerf Tiny, and F6 and F7 concern how the studies report their results and how they use the benchmark.

\begin{table}[htbp]
\caption{Summary of the main findings.}
\label{tab:summary}
\footnotesize
\begin{tabularx}{\linewidth}{l >{\raggedright\arraybackslash}p{3.6cm} X l}
\toprule
 & Finding & Evidence & RQ \\
\midrule
F1 & TinyML adherence & 72 of 205 empirical and framework or hardware studies (35\%) do not run ML on tiny hardware & RQ2 \\
F2 & Workload coverage & The four most frequent workload codes are tasks of the kind the suite includes, but 125 of 219 workloads (57\%) have no pair of data type and task in the suite; time series, the largest data type outside it, has 73 workloads & RQ3 \\
F3 & Dataset reuse & 18 of 133 studies (14\%) use at least one dataset of the suite, 16 of them framework or hardware studies, and 54 (41\%) create their own dataset & RQ3 \\
F4 & Architecture diversity & 62 of 133 studies (47\%) use a family outside the suite, and 54 of them also solve tasks outside it & RQ4 \\
F5 & Learning paradigms & 19 of 133 studies (14\%) train or adapt the model on the device & RQ4 \\
F6 & Reporting & Energy is reported in 58 of 133 studies (44\%), on-device preprocessing in 67 (50\%), and peak RAM in 71 (53\%) & RQ5 \\
F7 & Benchmark use & 10 of 39 framework or hardware studies (26\%) and 1 of 94 empirical studies use a workload of the suite; 61\% of the workloads of framework or hardware studies and 25\% of those of empirical studies match a pair of the suite & RQ3, RQ6 \\
\bottomrule
\end{tabularx}
\end{table}

RQ7 adds a result about the applications that surveys and theoretical studies point to, rather than about implemented workloads. Of these 271 applications, 242 (89\%) have a pair of data type and domain among the implemented workloads, and most of the 16 without any counterpart fuse data from several sensors or use sensors that no implemented workload uses. \autoref{sec:discussion} interprets these findings and derives from them candidate workloads for future revisions of the suite.
\section{Discussion}
\label{sec:discussion}

This section interprets the results of \autoref{sec:results} and discusses what they mean for benchmarking TinyML systems. \autoref{sec:key-findings} examines the findings of \autoref{tab:summary} and where the literature and MLPerf Tiny differ. \autoref{sec:extended-suite} turns these differences into a set of candidate items for an extended suite, each supported by evidence from the mapping. \autoref{sec:implications} discusses the implications of the findings for the TinyML community, \autoref{sec:future} points to open challenges and future directions, and \autoref{sec:threats} discusses the threats to the validity of this study.

\subsection{Key Findings}
\label{sec:key-findings}

\paragraph{The suite represents tasks of the literature, but not its data (F2, F3).} The largest difference between the literature and the suite is the type of data. Time series from sensors, such as inertial, ECG, EEG, and vibration signals, are the second most frequent data type in the included studies (73 workloads), and none of them has a counterpart in the suite. This gap is not new, since the use cases mapped before the release of the suite already included physiological and industrial sensor data \cite{Banbury2021benchmarking}. Surveys also point to sensor time series, which underlie 139 of the 271 applications that they mention (RQ7). Even where the tasks match, the data often do not. Only 14\% of the studies use any dataset of the suite, and 41\% create their own dataset, so a workload counted as covered by our criterion may still differ from the benchmark in its input size, its number of classes, and the characteristics of its data.

\paragraph{The open division frees the model, but not the task (F4, F5).} The diversity of models, by itself, is not a limitation of the benchmark, since the open division allows submitters to replace the reference model (\autoref{sec:bg-mlperf}). No division, however, allows a different task or test dataset. Moreover, most studies that use architecture families outside the suite also solve tasks that it does not cover: of these 62 studies, 54 have at least one such workload. A study that classifies falls from inertial data with a random forest, for example, cannot be evaluated in the benchmark, not even in the open division. The same applies to the 19 studies (14\%) that train or adapt models on the device, since the suite measures only inference.

\paragraph{The benchmark is used by its natural audience (F7).} The use of MLPerf Tiny is concentrated in framework or hardware studies, the natural audience of a benchmark. Not counting the paper that introduced the suite, which is also part of our sample, 9 of the other 38 studies of this type (24\%) use at least one of its workloads. Among the 94 empirical studies, only one uses the benchmark, and 40 of the 51 studies whose tasks match a pair of the suite do not use it. Empirical studies have goals other than comparing hardware, but they also compare models and report costs, and they do so without a common basis (F6). We therefore read the low use among them as a sign of a missing reference for their tasks rather than as a rejection of the benchmark. The limitations that the studies report point in the same direction (\autoref{tab:limitations}), since most concern the scope of the tasks and the treatment of preprocessing, and the designers of the suite already planned benchmarks for wearables, medical devices, and environmental monitoring, domains that our mapping finds outside the suite.

\paragraph{Reporting makes the literature hard to compare (F6).} The difficulty of comparing TinyML systems, which motivates benchmarks, is visible in how the studies report their results. Latency and model size are reported by most studies (86\% and 85\%), but peak RAM (53\%), on-device preprocessing (50\%), and energy (44\%) by about half or fewer, and the reported values refer to different scopes, from a single layer to the full application cycle, and are sometimes measured and sometimes estimated by tools. Of the 80 studies with at least one workload based on audio or time series, 36 describe preprocessing that runs on the device, and only 7 state that it is included in the reported latency or energy.

\paragraph{The term TinyML is used more broadly than its definition (F1).} More than one third of the empirical and framework or hardware studies returned by the search (72 of 205) do not run ML on tiny hardware, mostly because the microcontroller only collects data that are processed elsewhere (28 studies) or because the model runs only on single-board computers, smartphones, or computers (20). This suggests that the term is also used for IoT systems with machine learning and for edge AI in general (\autoref{sec:bg-terms}), although our data do not show why the authors chose it. Counts of ``TinyML'' publications therefore include many studies that do not meet a hardware-based definition, so mapping studies and benchmarks must state their definition explicitly.

\subsection{Towards an Extended Suite}
\label{sec:extended-suite}

The findings above show where the literature and the suite differ, but not which of these differences an extension should address first. In this subsection, we derive a set of candidate items for an extended suite from the mapping. An item enters the set if it covers a gap in data or task that the mapping shows, or if it exercises an operation or execution mode that the current workloads do not, such as attention, recurrence, decision trees, or training on the device. Each item is defined by a task, a reference model family, and a dataset, and we only propose pairs of task and model family that already appear in studies of our corpus that deploy on tiny hardware. \autoref{tab:candidates} lists the items and the evidence for each one, computed by a script from the extraction sheet, present in the supplementary material.

\begin{table}[htbp]
  \caption{Candidate items for an extended suite. Evidence counts are numbers of included empirical and framework or hardware studies, except where stated. All the studies that define each item (E1 to E6) deploy on tiny hardware.}
  \label{tab:candidates}
  \footnotesize
  \begin{tabularx}{\linewidth}{l >{\raggedright\arraybackslash}p{3.1cm} >{\raggedright\arraybackslash}p{2.2cm} >{\raggedright\arraybackslash}p{2.6cm} >{\raggedright\arraybackslash}X}
    \toprule
    Item & Task and dataset & Reference model & Reason for inclusion & Evidence in the mapping\\
    \midrule
    E1 & Activity, gestures, and falls from inertial data; UCI-HAR & 1D CNN & Gap: inertial time series & 19 workloads in 18 studies; CNN in 11; CNN with UCI-HAR in 5\\
    E2a & Network intrusion detection; TON\_IoT & Random forest & Gap: tabular data; decision trees & 8 studies; trees in 5; random forest with TON\_IoT in 1\\
    E2b & Network intrusion detection; TON\_IoT & MLP trained on the device & On-device training & 3 of the 8 studies train on the device; MLP with TON\_IoT in 2\\
    E3 & ECG classification, with filtering on the device; MIT-BIH Arrhythmia & Small transformer & Gap: physiological signals; attention; preprocessing & 7 studies; MIT-BIH in 6; transformer with MIT-BIH in 2\\
    E4 & Anomaly detection from vibration; CWRU or IMS Bearing & Open (no convergence) & Gap: industrial vibration signals & 5 studies, with 5 model families; 4 with their own data; public data in 1\\
    E5 & Photovoltaic power forecasting; State Grid solar data \cite{Chen2022StateGrid} & LSTM or GRU & Gap: regression; recurrence & 26 regression workloads; 3 forecasting studies, all recurrent, with 4 different datasets\\
    E6 & Object and face detection; WIDER FACE, Pascal VOC & Lightweight CNN detector & Peak RAM; post-processing & 4 studies, all CNN; peak RAM reported in 3\\
    Rule & All workloads with audio or time-series input & -- & Preprocessing measured with inference & 7 of 80 studies with such workloads include preprocessing in their measurements\\
    \bottomrule
  \end{tabularx}
\end{table}

\paragraph{Sensor time series (E1, E3, E4, E5).} Time series are the largest gap between the literature and the suite, and four of the items address them. Inertial data for activity, gesture, and fall recognition (E1) form the largest group, with 19 workloads in 18 studies. Most of these studies use convolutional networks (11 of 18), so the reference model of E1 is a one-dimensional CNN applied to the raw inertial signal, rather than to engineered features; E1 adds representativeness rather than a new operation. ECG classification (E3) brings physiological signals, and we propose a small transformer as its reference model. Transformers and attention appear in 8 studies but in no workload of the suite, and two studies run transformers on the MIT-BIH Arrhythmia Database on microcontrollers (S177 and S203). Attention requires operations that convolutional and dense layers do not exercise, such as softmax, normalization, and products between two activations. In S177, the filtering and the detection of heartbeats also run on the device, which makes E3 a natural workload for measuring preprocessing. Anomaly detection from vibration (E4) addresses the industrial domain, whose absence from the suite is one of the limitations reported by the literature (S117). Here the literature has not converged on a model. The five studies use clustering, autoencoders, isolation forests, CNNs, and dense networks, four of them treat the task as anomaly detection rather than fault classification, and four use their own data. We therefore propose the task and the public datasets, and leave the reference model open; a dense autoencoder, as in the anomaly detection workload of the suite, would allow audio and vibration to be compared under the same model. Finally, regression is absent from the suite, although the literature has 26 regression workloads. Photovoltaic power forecasting (E5) is the regression task with the most consistent evidence, since its three studies deploy on microcontrollers and all of them use recurrent networks, which also brings recurrence into the suite. Each of them uses a different dataset, and we propose the public data of the Renewable Energy Generation Forecasting Competition of the Chinese State Grid \cite{Chen2022StateGrid}, used by one of these studies (S142), which cover two years of generation and weather data at 15-minute intervals from eight solar stations. Battery health estimation, the most frequent regression code, was not chosen because only one of its four studies deploys on tiny hardware.

\paragraph{Tabular data, decision trees, and training on the device (E2).} Network intrusion detection is the most frequent task based on tabular data (8 studies), a data type that has no workload in the suite. Random forests appear in 5 of these studies, and trees exercise the hardware differently from neural networks, since inference is a sequence of comparisons and branches with irregular memory access, the model is often stored in flash, and the latency depends on the input. A single inference takes microseconds, so the measurement must repeat many inferences and report the distribution of latency rather than a single value. Intrusion detection is also the task in which training on the device appears most often, in 3 of the 8 studies (S155, S242, S253), two of which train an MLP on TON\_IoT. We therefore propose two modes on the same dataset, inference with a random forest (E2a) and training of an MLP on the device (E2b), so that the costs of inference and training can be compared for the same task. Training needs metrics that inference benchmarks do not define, such as the accuracy reached after a given number of updates, the energy per update, and the peak memory with gradients and optimizer state, so E2b should have its own run rules.

\paragraph{Object detection (E6).} Object detection is the only item based on images, and it appears in 4 studies, all of them framework or hardware studies, two of which run on custom chips. Compared with classification, detection produces larger activations and requires post-processing, such as sorting and suppressing overlapping boxes, so it stresses peak memory more than the image workloads of the suite. Three of the four studies report their peak RAM, which is the cost that motivates this item.

\paragraph{Measuring preprocessing.} We do not propose a workload for preprocessing, but a measurement rule by which every workload with audio or time-series input, including keyword spotting, anomaly detection, and streaming wake word, reports its latency and energy both for inference alone and end to end, with the preprocessing defined by the reference implementation. The first version of the suite left preprocessing out of the measurement window and listed it among the limitations to address \cite{Banbury2021mlperf}, and our data show why this matters. Only 7 of the 80 studies with such workloads include preprocessing in their measurements, and in the two studies of our corpus that report both values, its weight differs by orders of magnitude. In S154, computing a spectrogram and running inference takes 830\,ms, against about 15\,ms for inference alone, while in S177 preprocessing takes 0.77\,ms per sample against 4.28\,ms per inference. Fixing the preprocessing in the reference implementation also prevents submitters from moving part of the model into the feature extraction, which is the concern that led the designers of the suite to exclude it.

\paragraph{Reference platforms.} MLPerf Tiny does not fix the hardware, since each submitter chooses its own, but reference implementations must be validated on some platform. The platforms most used in our corpus offer a natural set, namely the nRF52840 (29 studies), with a Cortex-M4F core, the STM32H7 family (22 studies), with a Cortex-M7 core and cache, the original ESP32 (23 studies), the most used platform outside the Arm architecture, and the RP2040 (7 studies), the most used 32-bit microcontroller without a floating-point unit. A set chosen only by frequency, however, reflects the hardware that the literature has used so far rather than the hardware that is reaching the market. Only 10 studies use a dedicated accelerator, ASIC, or FPGA, and only 4 use Cortex-M33 or M55 cores, while microcontrollers with neural accelerators are becoming available \cite{stm32n6}. The reference set should therefore include at least one microcontroller with a neural accelerator, and RISC-V, used in 14 studies, deserves a platform of its own.

\paragraph{What this proposal does not cover.} The items are candidates derived from the literature, not validated benchmarks. We do not propose quality targets or complete run rules, and the claims about how each item stresses the hardware are qualitative and must be confirmed by measuring the reference implementations. The evidence is also uneven, since E1 rests on 18 studies, while E2b, E3, and E5 rest on two or three studies each, and E4 still lacks a reference model. Finally, some limitations are inherent to any benchmark with a fixed set of workloads. Each new item increases the cost of submission, the hardware ranges from plain microcontrollers to devices with neural accelerators, which makes a single set of reference models hard to choose, and reference models age as the field evolves. These trade-offs call for periodic revisions of the suite, which repetitions of the mapping can inform (\autoref{sec:future}).

\subsection{Implications}
\label{sec:implications}

\paragraph{For TinyML researchers.} The results of RQ5 suggest a minimal set of information that would make studies comparable, namely the platform and the core on which inference runs, the numeric format of the deployed model, its size and peak RAM, latency and energy, each with its scope and an indication of whether it was measured or estimated, and whether on-device preprocessing is included in these values. Studies should also state where inference runs, since a large share of the studies returned by the search run inference elsewhere (F1). Finally, 41\% of the studies create their own dataset; publishing these datasets would allow later work to compare with them and would help close the gaps in public data that limit items such as E4.

\paragraph{For benchmark maintainers and hardware developers.} The extended suite of \autoref{sec:extended-suite} gives maintainers an ordered starting point. E1, E3, and the measurement rule rest on the strongest evidence and address the largest gap, while E4 needs a reference model before it can be specified, and E2b needs its own run rules; the workload catalog and the scripts allow maintainers to recompute this evidence for other definitions of the items. For hardware and compiler developers, evaluating mainly with the workloads of MLPerf Tiny may lead to optimizing a narrow set of operations, such as quantized convolutions, while the literature also uses trees (20 studies), recurrent networks (15), and transformers (8). The 17 studies that use only non-neural models run them mostly with runtimes outside the main frameworks or with custom code, and mixed precision is the second most frequent numeric format (23 of the 83 studies that report it). Items such as E2a, E3, and E5 would make these operations part of the evaluation of hardware and runtimes.

\subsection{Open Challenges and Future Directions}
\label{sec:future}

Surveys and theoretical studies point to many applications of TinyML, often presented as directions for the field. Most of them already have a counterpart in the literature, since 242 of the 271 applications that these studies mention (89\%) share a data type and a domain with a workload implemented by the included studies, although this criterion only requires the same data type and domain and does not show whether the same task has been solved. The applications without a counterpart in our sample are concentrated in two groups (\autoref{tab:ideas}), namely systems that fuse data from several sensors, such as blood-pressure estimation from ECG and PPG, and systems based on sensors that no included study uses, such as event cameras, tactile sensors, LiDAR, and UWB radar.

Our results also point to directions that the surveys do not emphasize and that remain little explored in our sample, and therefore open room for further work. On-device learning appears in 19 of the 133 studies (14\%), few studies measure the full cost of a workload, including preprocessing, and non-neural models are mostly run with custom code, which suggests a lack of runtime support for them. The natural next step of this work is to implement the items of \autoref{tab:candidates}, choosing the reference model of E4, defining quality targets and run rules, and measuring the reference implementations on the reference platforms, which would also test the qualitative claims about how each item stresses the hardware. Since the protocol and the scripts used for the systematic mapping conducted in this work are public, the mapping can also be repeated over time, or extended to more studies per year or to other databases, to test whether the findings hold.

\subsection{Threats to Validity}
\label{sec:threats}

We discuss the threats to validity following the categories of \citet{Petersen2015}.

\paragraph{Descriptive validity.} Data extraction was supported by a language model, which may misread tables or invent details. To reduce this risk, every decision on eligibility and on MLPerf Tiny had to be supported by a literal excerpt, a script checked these excerpts against the full texts, and every record was reviewed manually (\autoref{sec:validation}). The review kept all 263 eligibility decisions of the model and changed only 6 of the 2,949 closed cells (0.2\%), which may reflect the quality of the extraction but also automation bias, that is, a reviewer who accepts what the model proposes, and our data cannot separate the two. The review was not entirely passive, since it corrected an excerpt that the model had edited and found a systematic error of the model in the data types of the workload ideas. A later check of the dataset and model fields, however, corrected the records of ten studies (\autoref{sec:validation}), which shows that errors remained after the review and that others may remain in fields that were not checked again. We publish the records of the model, the final records, the excerpts, and the notes that document each correction, so that the extraction can be audited. The preliminary round, which only produced the workload catalog, used two versions of the DeepSeek model, DeepSeek-V3.2 and the DeepSeek-V4 preview, and was only partially kept. Since the catalog was reviewed manually and all results come from the final round, its effect is limited. The extraction form records at most six workloads and five models per study, and five studies reached the first limit and ten the second, so some of their workloads or models may be missing. Finally, dataset names are mapped to canonical datasets, and cores and platforms are inferred from part numbers and boards, by rules that are published with the scripts together with their result for each study.

\paragraph{Theoretical validity.} The sample consists of the most cited studies of each year and database, so it favors influential studies, and citation counts are not comparable across databases. In Google Scholar, and in IEEE Xplore for 2025, these studies were selected from the records collected in the default ranking of the database, whose relevance criterion is not public, and the manual collection in Google Scholar, over several days, may have missed studies indexed during this period. Duplicates were not replaced, so the number of unique studies per year varies from 40 to 50. The year 2026 is only partially covered, and its studies had little time to receive citations. The search string retrieves only studies that use the term TinyML or that combine machine learning and microcontrollers. Finally, our strict definition of TinyML (\autoref{sec:criteria}) deliberately excludes studies that other authors would consider TinyML.

\paragraph{Generalizability.} The findings describe the most cited TinyML studies from 2021 to 2026 in the three databases and may not hold for the less cited literature or for other sources. The databases differ in the study types they return (\autoref{sec:res-rq1}). IEEE Xplore returned the most framework or hardware studies, almost all of them IEEE publications, and Scopus the most surveys, so a mapping based on a single database could give a different profile of the field. The extended suite is affected in the same way, since several of its items rest on two to five studies, and a larger sample could change their evidence or point to other items.

\paragraph{Interpretive validity.} The comparison with MLPerf Tiny depends on the rules we defined. A workload counts as covered by the suite when it has the same data type and task as one of the workloads of the suite, even if its dataset, input size, or number of classes differ. The 43\% of workloads with such a pair (\autoref{sec:res-rq3}) is therefore the largest share that the suite could cover, and the share that it actually covers is smaller. In the same way, an application pointed to by a survey counts as implemented when an included study has a workload with the same data type and domain, even if that workload solves a different task, so the 89\% of applications with a counterpart (\autoref{sec:res-rq7}) is also a maximum. For this reason, we report each dimension of the comparison separately rather than combining them into a single measure of coverage. We count subsets of a dataset under the parent dataset, which can only increase the number of studies that use a dataset of the suite, and we do not count datasets used only for pre-training. Datasets, families, and paradigms are recorded per study, so a study contributes them to each of its workloads, also in the evidence for the extended suite; the published per-study tables allow each count to be checked. The extended suite also reflects our choices of inclusion criteria, grouping of workload codes, and reference models, and other choices supported by the same data could produce a different set. Whether the suite is representative also depends on its goal. If it only compared hardware, the coverage of tasks would matter less, but the open division, which allows other models, shows that it also aims to compare models and software. Finally, RQ6 counts only mentions of the benchmark by name in the body of the text, and it measures its use in the literature, not the official submissions to MLCommons.

\paragraph{Repeatability.} Every number in this paper can be reproduced from the supplementary material, but repeating the extraction itself may give different records, since language models accessed through web interfaces are not deterministic and change over time.

\section{Conclusion}
\label{sec:conclusion}

This paper asked which machine learning applications and architectures are of greatest current interest in TinyML and to what extent they are covered by the field's standard benchmark suite, MLPerf Tiny. We answered it with a systematic mapping of the 266 most cited studies from 2021 to 2026 in three databases, of which 191 met the eligibility criteria, including a hardware-based definition of TinyML. The suite covers the most frequent tasks of the literature, image and audio classification, and is used mainly by framework or hardware studies, whose workloads largely match its tasks. The literature, however, also extends in other directions. Sensor time series are nearly as frequent as images and have no counterpart in the suite, almost half of the studies use architecture families outside it, and some train or adapt models on the device. The first two come mostly from empirical studies, whose workloads match the tasks of the suite much less often (25\% against 61\%), which suggests a partial decoupling between research on TinyML applications and research on the systems that run them. Energy, memory, and preprocessing are also reported too irregularly to be compared.

These differences concern tasks and data more than models, because the open division already accommodates other models but no division accommodates other tasks. From the mapping, we derived candidate workloads for future revisions of the suite, covering inertial and physiological time series, vibration, regression, object detection, and tabular data, including training on the device, each grounded in tasks and model families that already appear together in studies deployed on microcontrollers. We also propose that workloads with audio or time-series input report their cost with and without preprocessing, which only 7 of the 80 studies with such workloads include in their measurements. These candidates are not validated benchmarks, since some rest on a few studies, one still lacks a reference model, and their reference implementations and run rules remain to be defined and measured. We release the workload catalog, the extraction protocol, the extraction records, and the scripts of this study, so that the mapping can serve as an evidence base for such revisions and be repeated as the literature changes.


\begin{acks}
This study was financed in part by the Coordenação de Aperfeiçoamento de Pessoal de Nível Superior -- Brasil (CAPES) -- Finance Code 001. We used generative AI tools in this work, as described in \autoref{sec:validation}. DeepSeek (web chat, DeepThink mode) supported the preliminary extraction round that was used to build the workload catalog, and Claude Opus~5.5 (Anthropic) supported the final eligibility assessment and data extraction, the development of the analysis scripts and figures, and the revision and editing of the manuscript text. All outputs were reviewed by the authors, who take full responsibility for the content of this paper.
\end{acks}


\bibliographystyle{ACM-Reference-Format}
\bibliography{references}



\end{document}